\documentclass[]{TEAI}

\usepackage[utf8]{inputenc}
\usepackage{tabularx}
\usepackage{enumitem}
\usepackage{array}
\usepackage{needspace}
\pretocmd{\section}{\FloatBarrier\Needspace{6\baselineskip}}{}{}
\newcolumntype{Y}{>{\raggedright\arraybackslash}X}

\DeclareMathOperator{\Lev}{Lev}

\title{OpenOCRv2 Technical Report\\[4pt]{\large Towards the 2.0 Era of Open-Source General OCR Systems}}

\author{
    Xingsong Ye\textsuperscript{1,*},
    Yongkun Du\textsuperscript{1,*},
    Yuchen Su\textsuperscript{1},
    Yanglin Huang\textsuperscript{1},
    Zhixian Li\textsuperscript{1},\\
    Cong Xu\textsuperscript{1},
    Leyu Zhou\textsuperscript{1},
    Conghan Yue\textsuperscript{1},
    Zuxuan Wu\textsuperscript{1},
    Yu-Gang Jiang\textsuperscript{1},
    Zhineng Chen\textsuperscript{1,$\dagger$}
}
\affiliation[1]{\mbox{Institute of Trustworthy Embodied AI, Fudan University}}

\correspondence{\email{zhinchen@fudan.edu.cn}}
\checkdata[Project]{%
  \href{https://github.com/Topdu/OpenOCR}{\nolinkurl{github.com/Topdu/OpenOCR}}%
  \enspace\&\enspace
  {\checkdatafont\bfseries Model:}\ %
  \href{https://huggingface.co/Yesianrohn/OpenOCRv2}%
       {\nolinkurl{huggingface.co/Yesianrohn/OpenOCRv2}}%
}

\abstract{

Practical optical character recognition (OCR) should return both the text in an image and its location accurately and efficiently across scenes, documents, and languages. General vision-language models (VLMs), despite their versatility, can hallucinate text, struggle with text localization, and are difficult to deploy on edge devices. Alternatively, dedicated OCR systems, such as the first-generation OpenOCR system, can read text more efficiently, but still remain limited by their model capability. We argue that the next generation of general OCR should support multiple recognition paradigms, cover more languages, and maintain high accuracy and fast inference. Achieving these goals requires scalable data construction and efficient task-specific models to advance together. We develop OpenOCRv2. It combines our advances in text detection and recognition with a large-scale automated data engine based on heterogeneous model predictions. The data engine aligns the predictions of three heterogeneous annotators at the text-instance level, selects consensus transcriptions while retaining valid text regions, and turns 12M+ diverse images into 60M+ recognition crops and 8M+ detection images. Adding existing open-source data brings the totals to 9M+ detection images and 90M+ recognition crops. Architecturally, OpenOCRv2 combines our compact, low-rank-contour detector of 9M parameters with two recognizers that share a strong visual encoder: a 37M-parameter autoregressive (AR) model and a 22M-parameter connectionist temporal classification (CTC) model. We compare OpenOCRv2 with eight dedicated OCR systems and seven VLMs on a benchmark suite of 35 tasks covering end-to-end text spotting, multilingual text reading, short-text and full-page OCR, text grounding, and counting. The AR pipeline ranks among the top three on 29 tasks in the dedicated OCR comparison. With fewer than 50M parameters, OpenOCRv2 achieves state-of-the-art general OCR performance while maintaining inference speed comparable to leading systems. 

}

\begin{document}
\maketitle
\renewcommand{\thefootnote}{}
\footnotetext{$^*$Equal Contribution. $^\dagger$Corresponding author.}
\renewcommand{\thefootnote}{\arabic{footnote}}

\section{Introduction}
\label{sec:intro}

Optical character recognition (OCR) turns the text in an image into machine-readable strings together with their locations~\cite{ye2015text,long2021scene,li2026ocrfoundationmodelera}. Search, document analysis, and downstream language applications rely on both outputs because the location ties a recognized string to a document field, a page region, or an object in a scene. Vision-language models (VLMs) perform well in end-to-end text recognition~\cite{qwen25vl,hunyuanocr,team2026qwen3}, document parsing~\cite{paddleocrvl,mineru25,unirec,dolphinv2,liu2026monkeyocrv2,xiaomiocr0}, and task-conditioned understanding~\cite{hunyuanocr15,ovisocr3,xiaomiocr0}. However, they can hallucinate text, struggle with precise text localization, and are difficult to deploy on edge devices. Dedicated OCR systems such as PP-OCR~\cite{ppocr,ppocrv3}, MMOCR~\cite{mmocr} and OpenOCR~\cite{openocr} deliver this capability with a text detector followed by a text recognizer, where PP-OCRv5~\cite{ppocrv5} and PP-OCRv6~\cite{ppocrv6} show that data curation and model design continue to increase the accuracy of such compact systems. Their task-specific design, however, limits their flexibility beyond the OCR functions they support. Nevertheless, dedicated OCR systems remain a practical choice when an application needs explicit text regions, recognition of supplied crops, separate adaptation of detection and recognition to a new domain, or real-time inference on edge devices.

\begin{figure}[t]
\centering
\includegraphics[width=\textwidth]{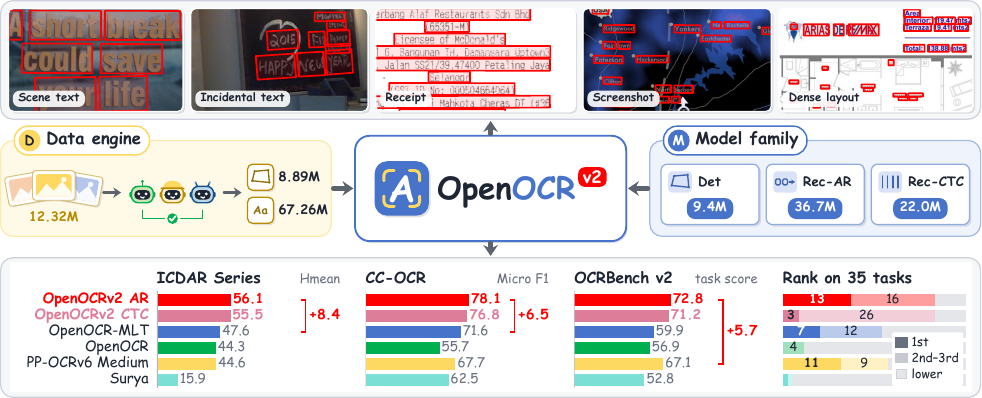}
\captionof{figure}{\textbf{OpenOCRv2 at a glance.} The data engine on the middle-left and the model family on the middle-right together support the system. The top row shows the regions returned by the AR pipeline on test images of the ICDAR Series Benchmark. The bottom row gives the overall scores of OpenOCRv2 and the four dedicated OCR baselines, the margin of AR over the strongest baseline, and the ranks across both OpenOCRv2 pipelines and the eight dedicated OCR systems on the 35 tasks.}
\label{fig:teaser}
\end{figure}

The training frameworks of such systems are mature, so their generalization now mainly depends on more advanced models and better training data. On the model side, text detection has progressed from box regression and segmentation to compact contour representations~\cite{east,dbnet,abcnet,ctnet,textdct,lranet,textdctv2,tsdt,prism}, and text recognition from recurrent models with connectionist temporal classification (CTC) to visual Transformers with strong CTC and attention decoders~\cite{crnn,nrtr,abinet,svtr,parseq,svtrv2,cppd,igtr}. The OpenOCR team has developed leading algorithms for both text detection and recognition, but adapting these advances to a compact general OCR system that covers multiple recognition paradigms and more languages remains challenging. Detection must handle text of varied shapes without excessive computation, while recognition must cover multiple scripts and support different accuracy and speed requirements.

On the data side, real-world images cover scenes, documents, screenshots, and scripts that these models encounter in practice, but they carry no labels. Dedicated OCR systems and VLMs can annotate these images at scale and provide predictions for text locations and transcriptions. Their outputs often disagree. For example, two annotators may find the same text region but read it differently, or one may represent it with an oriented quadrilateral and the other with an axis-aligned box. Predictions that refer to the same text instance must therefore be aligned before their labels can be used. These disagreements affect detection and recognition differently. When annotators locate the same text but disagree on its transcription, the detected region can still supervise localization, whereas the disputed string would introduce noise into recognition training. This motivates constructing separate detection and recognition supervision from the aligned predictions.

Motivated by these observations, we present OpenOCRv2, a general OCR system that combines these detection and recognition advances with an automated data curation engine. The data engine runs two dedicated OCR systems and one VLM on every image, aligns their predictions at the text-instance level, and accepts a transcription only when at least two annotators agree. It then exports two training sets from the same images. The detection set retains detected text boxes and polygons as localization targets even when their transcriptions lack consensus, while the recognition set keeps only crops with consensus transcriptions. After removing images with invalid polygons or extensive disagreement, the engine exports 8.9M full-image detection samples from 12.3M unlabeled real-world images. The same image collection yields 67.3M recognition crops. We also collect publicly available datasets containing 486K detection images and 23.3M recognition crops. Together, these provide approximately 9.4M images for training the text detector and 90.6M crops for training the text recognizer.

\begin{figure}[t]
\centering
\includegraphics[width=\textwidth]{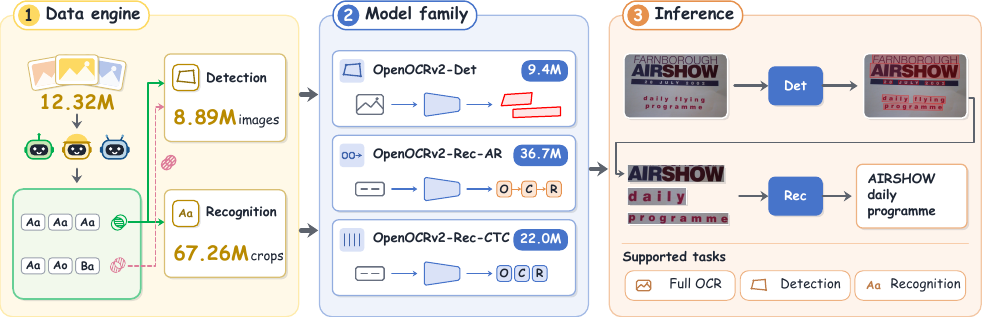}
\caption{\textbf{Overview of OpenOCRv2.} The offline data engine aligns predictions from heterogeneous annotators on unlabeled images to build separate detection and recognition sets. The detection set retains detected text regions even when their transcriptions lack consensus, while the recognition set contains only crops with consensus transcriptions. Each pipeline combines the detector with one recognizer and returns polygons, transcriptions, and confidence scores.}
\label{fig:overview}
\end{figure}

Architecturally, OpenOCRv2 draws on Prism~\cite{prism} and SVTRv2~\cite{svtrv2}, two leading methods for text detection and recognition, respectively, and adapts their designs for a general OCR pipeline. OpenOCRv2-Det combines a compact backbone and deformable feature adapters with low-rank contour prediction and complementary dense and sparse supervision, keeping its size below 10M parameters. OpenOCRv2-Rec adapts staged visual modeling with convolutional local blocks followed by global attention blocks and two-dimensional positional encoding for crops of different shapes. It comes as an autoregressive (AR) recognizer with 36.7M parameters and a CTC recognizer with 22.0M parameters. The two recognizers are trained independently and share one detector, forming two OCR pipelines. The AR pipeline offers higher accuracy but is slower because of token-by-token autoregressive decoding, while the CTC pipeline predicts in parallel and runs faster with slightly lower accuracy. Users can choose between the two pipelines according to their needs. Figure~\ref{fig:overview} shows how the data engine, the models, and the inference toolkit fit together.

We compare the two OpenOCRv2 pipelines with eight dedicated OCR systems and seven VLMs on a suite of 35 tasks covering scene text spotting, multilingual text reading, short-text, region, and full-page OCR, text grounding, and counting across the ICDAR Series Benchmark~\cite{icdar2013,icdar2015,sroie,hiertext2023,maptext2025}, CC-OCR~\cite{ccocr}, and OCRBench v2~\cite{ocrbenchv2}. In the comparison with the eight dedicated OCR systems, the two pipelines take the top two overall scores on every benchmark (Figure~\ref{fig:teaser}), and the AR pipeline exceeds the strongest baseline by 8.44, 6.52, and 5.71 points, respectively. Its accuracy is also consistent across tasks, with a top-three rank on 29 of the 35 tasks and no rank below fifth. This highlights OpenOCRv2's broad applicability and consistently strong performance across diverse OCR tasks.

This report makes three main contributions.
\begin{itemize}[leftmargin=1.3em,itemsep=3pt,topsep=3pt]
  \item We develop a scalable data curation engine that aligns heterogeneous annotations by text instance, selects transcriptions by consensus, and exports separate detection and recognition supervision from one image collection. It yields new training resources of 8.89M detection images and 67.26M recognition crops.
  \item We combine advanced detection and recognition algorithms with targeted improvements for accuracy. The resulting compact general OCR system comprises a 9.4M-parameter detector and two recognizers with 36.7M and 22.0M parameters to offer different trade-offs between accuracy and speed.
  \item We report comprehensive results on 35 tasks for OpenOCRv2, eight dedicated OCR systems, and seven VLMs, demonstrating OpenOCRv2's strong performance. In addition, we release our pretrained models, training configurations, modular inference and export tools for reuse by the OCR community.
\end{itemize}

\section{Data Engine}
\label{sec:data}

\begin{figure}[t]
\centering
\includegraphics[width=\textwidth]{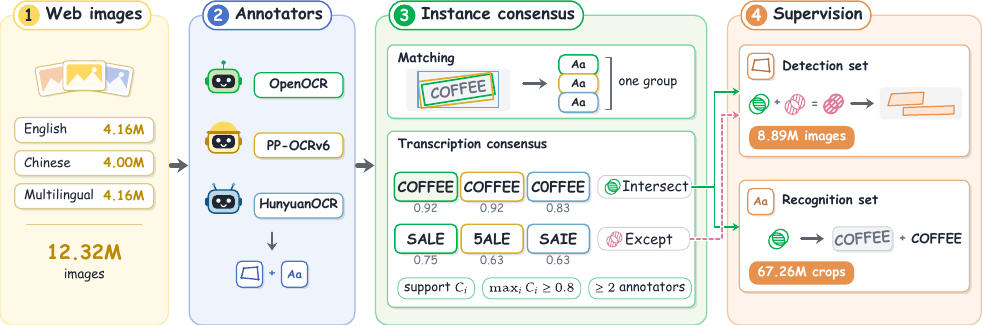}
\caption{\textbf{Data engine.} Three annotators label every image. Their predictions are grouped by text instance, and the transcriptions of each group are compared. Detected text boxes and polygons supply detection targets even when their transcriptions lack consensus, while only groups with consensus transcriptions supply recognition crops. The outline color of a word marks its annotator. The two word groups are illustrative, with supports computed by Eq.~(\ref{eq:consensus}).}
\label{fig:engine}
\end{figure}

The English, Chinese, and multilingual input subsets are drawn from filtered LAION-5B images~\cite{laion5b}.
The data engine labels unlabeled images in three steps (Figure~\ref{fig:engine}). Three annotators label every image. Their predictions are grouped by text instance, and the transcriptions within each group are compared to decide what each task receives as supervision.

\subsection{Sources and Annotators}
\label{sec:annotators}

The image collection consists of English, Chinese, and Multilingual subsets that were gathered separately, and it covers scene photographs, documents, screenshots, and other images that contain text. Three annotators label every image, namely OpenOCR~\cite{openocr}, PP-OCRv6~\cite{ppocrv6}, and HunyuanOCR~\cite{hunyuanocr}, and OpenOCR uses its multilingual model on the multilingual subset~\cite{scriptmoe}. OpenOCR and PP-OCRv6 are dedicated OCR systems released by academia and industry, respectively. Each combines a text detector with a text recognizer. HunyuanOCR is a VLM. The three annotators therefore provide different localization and transcription hypotheses for the same text.

\subsection{Geometry-Aware Instance Matching}
\label{sec:matching}

The data engine first groups the predictions that refer to the same text instance. Polygon IoU is the main spatial cue, and enclosure and containment tests complement it, because one annotator may return an oriented quadrilateral and another an axis-aligned box around the same rotated or elongated text. Each group holds at most one prediction from each annotator. Duplicate predictions from one annotator add no support.

\subsection{Transcription Consensus}
\label{sec:consensus}

The data engine then compares the transcriptions within each group. A normalization step first removes superficial differences in character width, case, spacing, and punctuation. Let $a(y_i,y_j)$ be the normalized edit similarity between two candidate strings, where the edit distance is divided by the length of the longer string. For a group of $m$ candidates, the support of candidate $i$ is
\begin{equation}
 C_i=\frac{1}{m-1}\sum_{j\ne i}a(y_i,y_j),\qquad m\geq 2.
\label{eq:consensus}
\end{equation}
A group yields a consensus transcription when at least two annotators contribute and the highest support is at least $0.8$. The selected label is the original string of the candidate with the highest support, so it keeps that candidate's capitalization and spacing. The data engine selects the geometry separately from the transcription. An oriented region can accompany the selected text when the two come from different annotators.

\subsection{Task-Specific Supervision}
\label{sec:taskdata}

Detection and recognition draw different supervision from the same groups. For detection, a detected text box or polygon can remain a localization target even when its transcription lacks consensus. After invalid polygons and images with extensive disagreement are removed, the detection set retains these regions as positive targets. Difficult text therefore stays in the training data instead of becoming background. For recognition, label consistency matters most, so the recognition set keeps only crops from groups with consensus transcriptions and pairs each crop with its selected transcription and its size, which later supports sampling by aspect ratio.

\subsection{Corpus Statistics}
\label{sec:corpus}
\begin{figure}[t]
\centering
\includegraphics[width=\textwidth]{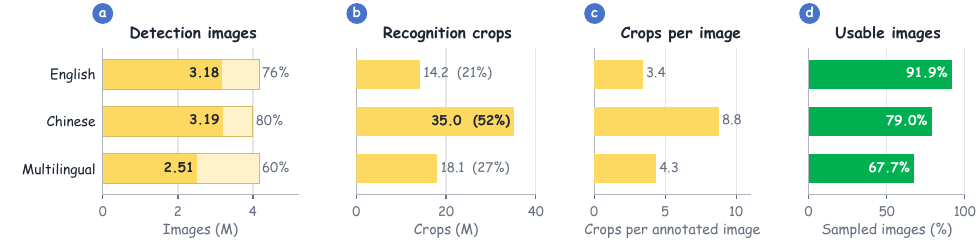}
\caption{\textbf{Label corpus by subset.} (a) Detection images, where the outline shows all annotated images and the percentage is the share exported. (b) Recognition crops and their share of the corpus. (c) Consensus crops per annotated image. (d) Share of usable images among sampled images per subset.}
\label{fig:corpus}
\end{figure}

The data engine annotates 12,324,498 images across the English, Chinese, and multilingual subsets and exports 8,886,741 full-image detection samples and 67,260,266 recognition crops (Table~\ref{tab:corpus}). The three subsets contribute similar numbers of images but very different numbers of crops (Figure~\ref{fig:corpus}). In Figure~\ref{fig:corpus}(a), the English, Chinese, and multilingual subsets yield 3.18M, 3.19M, and 2.51M detection images, accounting for 76\%, 80\%, and 60\% of the annotated images in their respective subsets. The Chinese subset yields 8.8 recognition crops with consensus transcriptions per image and accounts for 52\% of all crops, compared with 3.4 crops per image for the English subset. Image-based and crop-based sampling therefore produce different language and scene distributions. Diagnostics on 1,280 images sampled from each subset show a mean text agreement above $0.97$ in every subset, with the multilingual subset having the lowest proportion of usable images.

In addition to the data-engine outputs, we reuse public OCR datasets previously collected from OpenOCR. For detection, this collection contains approximately 486K training images from 14 datasets (train split): ArT~\cite{art}, COCO-Text~\cite{cocotext}, CTW~\cite{ctw}, HierText~\cite{hiertext}, LSVT~\cite{lsvt}, MTWI~\cite{mtwi}, OpenVINO~\cite{openvino}, RCTW-17~\cite{rctw17}, ReCTS~\cite{rects}, SCUT-HCCDoc~\cite{zhang2020scut}, ShopSign~\cite{shopsign}, TextOCR~\cite{textocr}, UberText~\cite{ubertext}, and MLT2019~\cite{mlt2019}, covering natural scenes, street views, web images, and handwritten documents. For recognition, we reuse and extend the multilingual OCR training corpus assembled for our previous work, ScriptMoE~\cite{scriptmoe}. It includes U14M-Filter~\cite{union14m}, BCTR-Train~\cite{bctr}, MLT2019-Train~\cite{mlt2019}, TextMuSS-10M~\cite{scriptmoe}, and our in-house synthetic and real-world datasets, providing approximately 23.3M recognition crops. Together with the data-engine outputs, these collections provide approximately 9.4M detection images and 90.6M recognition crops for training OpenOCRv2.

\begin{table}[t]
\centering\small
\caption{Labeled corpus produced by the data engine and annotation diagnostics. Usable is the share of images retained after consensus-based filtering, agreement is the mean text agreement, and non-consensus area is the median fraction of image area covered by text regions whose transcriptions lack consensus.}
\label{tab:corpus}
\setlength{\tabcolsep}{3pt}
\begin{tabular*}{\textwidth}{@{\extracolsep{\fill}}lrrrrrr@{}}
\toprule
 & \multicolumn{3}{c}{Corpus} & \multicolumn{3}{c}{Diagnostics} \\
\cmidrule(lr){2-4}\cmidrule(lr){5-7}
Subset & Annotated images & Detection images & Recognition crops & Usable & Consensus & Non-consensus area \\
\midrule
English & 4,163,327 & 3,183,547 & 14,166,375 & 91.9\% & 0.983 & 1.9\% \\
Chinese & 3,997,381 & 3,190,376 & 35,033,121 & 79.0\% & 0.984 & 0.5\% \\
Multilingual & 4,163,790 & 2,512,818 & 18,060,770 & 67.7\% & 0.978 & 2.4\% \\
\midrule
Total & 12,324,498 & 8,886,741 & 67,260,266 & & & \\
\bottomrule
\end{tabular*}
\end{table}

\section{Models}
\label{sec:models}

OpenOCRv2 consists of one detector and two recognizers (Table~\ref{tab:models}). A pipeline combines the detector with one recognizer, and the same components also run detection alone or recognize supplied crops. Given an image $I$, a pipeline returns
\begin{equation}
  \mathcal{O}(I)=\{(P_i,\hat{y}_i,s_i^{\mathrm{det}},s_i^{\mathrm{rec}})\}_{i=1}^{n},
\end{equation}
where $P_i$ is a text polygon, $\hat{y}_i$ is its recognized string, and $s_i^{\mathrm{det}}$ and $s_i^{\mathrm{rec}}$ are the detection and recognition confidences, respectively.
\emph{Full OCR} in Figure~\ref{fig:overview} refers to running detection and recognition on the entire input image. The paired polygons and transcriptions support end-to-end text spotting. The transcriptions can be assembled in reading order for full-page OCR and multilingual text reading, and the localized text instances also support text grounding and counting.

\begin{table}[t]
\centering\small
\caption{OpenOCRv2 model family. Parameter counts are read from the released weights and rounded. The two recognizers have independently trained weights.}
\label{tab:models}
\begin{tabularx}{\textwidth}{l r Y Y}
\toprule
Model & Parameters & Main components & Parameters by component \\
\midrule
OpenOCRv2-Det & 9.4M & HGNetV2-B4 backbone, two deformable adapters, low-rank contour head & Backbone 6.9M, adapters 1.6M, projection 0.85M, head 0.09M \\
OpenOCRv2-Rec-AR & 36.7M & Staged visual encoder, two-layer autoregressive decoder & Encoder 16.8M, decoder blocks 4.7M, vocabulary layers 15.1M \\
OpenOCRv2-Rec-CTC & 22.0M & Staged visual encoder, height pooling, CTC head & Encoder 16.8M, pooling projection 0.1M, classifier 5.1M \\
\bottomrule
\end{tabularx}
\end{table}

\subsection{OpenOCRv2-Det}
\label{sec:det}

\begin{figure}[t]
\centering
\includegraphics[width=\textwidth]{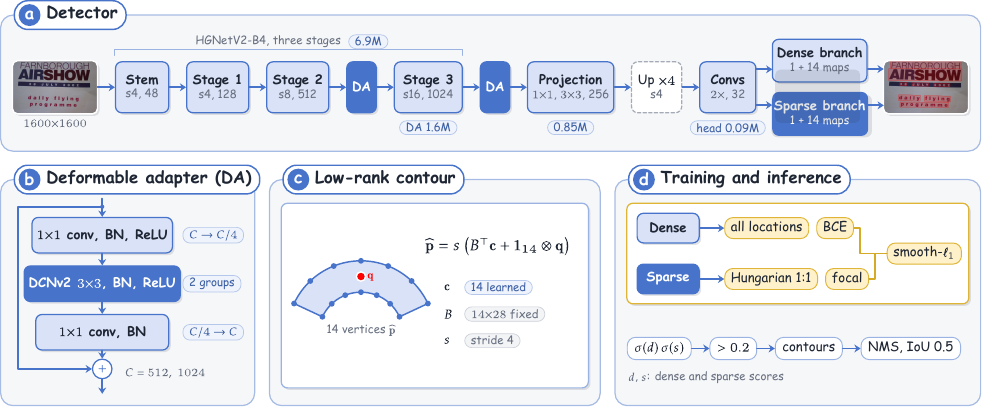}
\caption{\textbf{OpenOCRv2-Det.} (a) The detector with its output strides and channel widths, shown with a test image of ICDAR 2013~\cite{icdar2013} and the regions returned for it. Each branch outputs one score map and 14 coefficient maps, and the tags give parameter counts. (b) The deformable adapter inserted after Stage 2 and Stage 3. (c) A contour is reconstructed from 14 coefficients of a fixed basis. (d) Supervision of the two branches during training and the decoding steps at inference.}
\label{fig:det}
\end{figure}

OpenOCRv2-Det follows the low-rank contour representation and dual-assignment training of LRANet~\cite{lranet} and Prism~\cite{prism}. Its backbone is HGNetV2-B4~\cite{rtdetr} without the stride-32 stage, so the features end at stride 16 with 1,024 channels (Figure~\ref{fig:det}a). A deformable adapter follows the stride-8 stage and another follows the stride-16 stage. Each adapter is a residual bottleneck around one modulated deformable convolution~\cite{dcnv2}, which lets the sampling positions follow the text geometry while keeping the pretrained backbone intact (Figure~\ref{fig:det}b). A projection then reduces the features to 256 channels, bilinear upsampling by a factor of four restores stride 4, and two shared convolutions with 32 channels feed a dense branch and a sparse branch.

\paragraph{Low-rank contour prediction.} Each branch predicts a score and 14 contour coefficients at every location of the stride-4 map. Let $B\in\mathbb{R}^{14\times28}$ be a fixed basis derived from the annotated text shapes of Total-Text~\cite{totaltext}, $\mathbf{c}$ the coefficients predicted at location $\mathbf{q}$, and $s=4$ the stride. The contour in image coordinates is
\begin{equation}
 \widehat{\mathbf{p}}=s\left[B^\top\mathbf{c}+\mathbf{1}_{14}\otimes\mathbf{q}\right],
\label{eq:contour}
\end{equation}
which gives 14 vertices (Figure~\ref{fig:det}c). The basis stays fixed and the network learns the coefficients of each candidate instance, so fourteen numbers describe straight and curved text in one output format and the detector obtains contour points directly without tracing a segmentation mask.

\paragraph{Dense and sparse supervision.} The two branches share features and differ in how training targets are assigned (Figure~\ref{fig:det}d). The dense branch classifies every valid location with binary cross-entropy and hard-negative selection and regresses the contour at positive locations, which gives learning signals across each text region. The sparse branch assigns one location to each ground-truth instance by Hungarian matching, with a cost that combines classification and the distance of the reconstructed contour, and it applies focal weighting to the classification loss. The objective sums the classification and point terms of both branches,
\begin{equation}
 \mathcal{L}_{\mathrm{det}}=
 \sum_{b\in\{\mathrm{dense},\mathrm{sparse}\}}
 \left(\lambda_{b}^{\mathrm{cls}}\mathcal{L}_{b}^{\mathrm{cls}}
 +\lambda_{b}^{\mathrm{pts}}\mathcal{L}_{b}^{\mathrm{pts}}\right).
\label{eq:detloss}
\end{equation}
Both point terms are smooth $\ell_1$ losses on the reconstructed contours, so the regression supervises the final shape and the basis takes part in training. Ignored regions and padding are excluded from the classification targets.

\paragraph{Inference and region extraction.} At inference, the score of a location is the product of the dense and sparse classification probabilities. Locations scoring above $0.2$ are kept, their contours are reconstructed from the sparse coefficients, and non-maximum suppression at an IoU of $0.5$ on the enclosing boxes removes duplicates. The pipeline then converts each polygon to its minimum-area rectangle and extracts a rectified crop for the recognizer, rotating crops whose height is at least $1.5$ times their width by 90 degrees so that vertical text is read horizontally. The returned result keeps the original polygon.

\subsection{OpenOCRv2-Rec}
\label{sec:rec}

\begin{figure}[t]
\centering
\includegraphics[width=\textwidth]{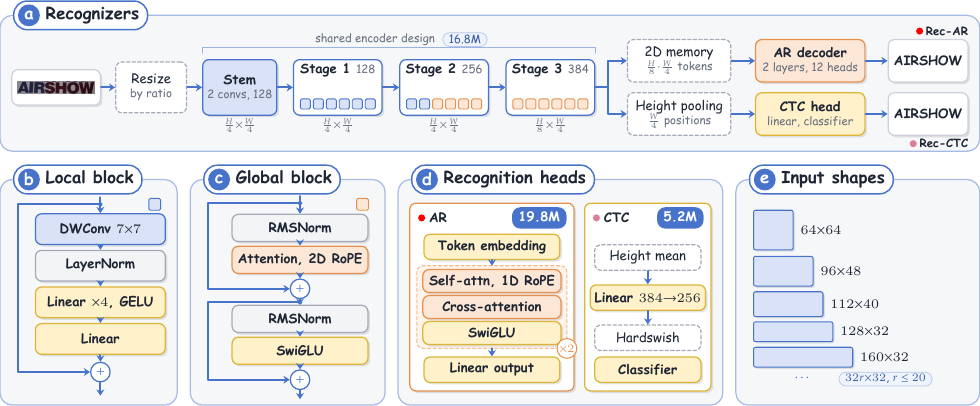}
\caption{\textbf{OpenOCRv2-Rec.} (a) The staged visual encoder and the two recognition paths, shown with a crop of the same test image and the two transcriptions. Each stage is drawn as its six blocks, blue for local and orange for global. (b) Local block. (c) Global block. (d) The two heads and their parameter counts. (e) Input shapes of the first five aspect-ratio groups, drawn to scale.}
\label{fig:rec}
\end{figure}

OpenOCRv2-Rec builds on the visual modeling of SVTR~\cite{svtr} and SVTRv2~\cite{svtrv2}. A stem of two stride-2 convolutions reduces both spatial dimensions by four, and three stages of six blocks each operate at 128, 256, and 384 channels (Figure~\ref{fig:rec}a). Local blocks follow the ConvNeXt design with a $7\times7$ depthwise convolution and a pointwise feed-forward path~\cite{convnext}, and global blocks use self-attention with RMS normalization~\cite{rmsnorm} and SwiGLU feed-forward layers~\cite{swiglu}. Stage 1 is entirely local, Stage 2 places two local blocks before four global blocks, and Stage 3 is entirely global, so the encoder models character appearance and nearby structure before it integrates evidence across the crop. The height is halved once more before Stage 3, while the width stays at one quarter of the input. Two-dimensional rotary position encoding supplies row and column coordinates to attention~\cite{rope}, and because it is computed for the current feature map, one encoder processes crops of different shapes.

\paragraph{Autoregressive recognition.} The AR recognizer keeps the final feature map as a two-dimensional visual memory with 384 channels. A two-layer decoder with 12 attention heads applies causal self-attention over the generated tokens and cross-attention to this memory (Figure~\ref{fig:rec}d), which gives the sequence probability
\begin{equation}
 p_{\mathrm{AR}}(y\mid I)=\prod_{t=1}^{L+1}p(y_t\mid y_{<t},E_{\mathrm{AR}}(I)),
\end{equation}
where the last token marks the end of the sequence. Training uses teacher forcing and cross-entropy with label smoothing of $0.1$. At inference, greedy decoding emits one token at a time and caches the attention keys and values, so every step reuses the visual memory.

\paragraph{CTC recognition.} The CTC recognizer averages the final feature map over its height, projects it from 384 to 256 channels, and classifies every horizontal position in parallel. The probability of a transcription sums over its alignment paths,
\begin{equation}
 p_{\mathrm{CTC}}(y\mid I)=\sum_{\pi\in\mathcal{B}^{-1}(y)}
 \prod_{t=1}^{T}p(\pi_t\mid E_{\mathrm{CTC}}(I)),
\end{equation}
where the collapse operation $\mathcal{B}$ merges consecutive repeated labels and removes blanks~\cite{ctc}. Because the encoder has already integrated global context~\cite{svtrv2}, inference takes the most probable label at each position and applies $\mathcal{B}$ in a single forward pass.

\paragraph{Vocabulary and input shapes.} Both recognizers use a multilingual dictionary with 19,683 entries~\cite{scriptmoe} and the same 16.8M-parameter encoder design, with separately trained weights. Crops are grouped by aspect ratio and resized to the shape of their group (Figure~\ref{fig:rec}e). The four lowest ratios use inputs of $64\times64$, $96\times48$, $112\times40$, and $128\times32$ in width and height, and wider crops use $32r\times32$ for ratio $r$ up to $20$, so short words and long text lines both keep proportions close to the original.

\subsection{Training}
\label{sec:training}

We train all three models on NVIDIA A800 GPUs with 80\,GB of memory each.
The detector training combines random region crops, which expose text at different scales, with single-instance crops, which place one complete word or line prominently in the image as an application does when it passes an already cropped region to the pipeline. Each cropped image is resized with its aspect ratio preserved and padded to a $1600\times1600$ canvas, with scale variation and horizontal flipping. Training lasts three epochs on eight GPUs, with 28 images per GPU. We use AdamW, a learning rate of $10^{-4}$ that decays polynomially toward $10^{-7}$, mixed precision, and an exponential moving average of the weights (Table~\ref{tab:training}).

The maximum sequence length is set to 100 characters for both recognizers, and PARSeq-style image augmentation increases appearance variation~\cite{parseq}. Both recognizers train for ten epochs with AdamW and a one-cycle schedule with one epoch of warmup, and the final checkpoint is selected as the exported model.

\begin{table}[htbp]
\centering\small
\caption{Principal training settings. Recognition batches are base values before adjustment by crop aspect ratio. All three models use AdamW and mixed precision.}
\label{tab:training}
\begin{tabularx}{\textwidth}{lccccc}
\toprule
Model & Epochs & Batch/GPU & Learning rate & Weight decay & Schedule \\
\midrule
OpenOCRv2-Det & 3 & 28 & $10^{-4}$ & 0.01 & Polynomial decay \\
OpenOCRv2-Rec-AR & 10 & 384 & $3.25\times10^{-4}$ & 0.05 & One cycle \\
OpenOCRv2-Rec-CTC & 10 & 512 & $3.25\times10^{-4}$ & 0.05 & One cycle \\
\bottomrule
\end{tabularx}
\end{table}

\section{Experiments}
\label{sec:eval}

\subsection{Experimental Setup}
\label{sec:setup}

\paragraph{Benchmarks.} We evaluate on three public benchmarks that together contain 35 tasks and 9,143 samples in total. The ICDAR Series Benchmark gathers 2,893 test images from five competition datasets, ICDAR 2013~\cite{icdar2013}, ICDAR 2015~\cite{icdar2015}, SROIE (ICDAR 2019)~\cite{sroie}, HierText (ICDAR 2023)~\cite{hiertext2023}, and MapText (ICDAR 2025)~\cite{maptext2025}, under one annotation format and one lexicon-free end-to-end protocol. CC-OCR~\cite{ccocr} contributes its multi-scene and multilingual text reading tracks with 23 subsets and 4,250 images. The OCRBench v2 Subset~\cite{ocrbenchv2} contains 2,000 samples of seven OCR tasks from the public test split. For OpenOCRv2 and the dedicated OCR systems, the 800 short-text crops go directly to the recognizer, and the other tasks use detection and recognition.

\paragraph{Evaluated systems.} Table~\ref{tab:eval-configs} lists the settings for the two OpenOCRv2 pipelines and eight dedicated OCR systems. The pipelines share the detector, differ in the recognizer, and run the released weights with a $1600\times1600$ detection input. The baselines are OpenOCR-MLT~\cite{scriptmoe}, OpenOCR~\cite{openocr}, PP-OCRv6 Medium~\cite{ppocrv6}, Surya~\cite{surya}, docTR~\cite{doctr}, EasyOCR~\cite{easyocr}, CnOCR~\cite{cnocr}, and Tesseract~\cite{tesseract}, each with its released models and supported vocabulary. All systems receive the same prepared inputs and are scored by the same evaluators.
The seven VLMs are Qwen4-35B-A3B~\cite{qwen4-35ba3b}, HunyuanOCR-1.5~\cite{hunyuanocr15}, PaddleOCR-VL-1.8~\cite{paddleocrvl18}, MiniCPM-OCR 1.0~\cite{minicpmocr10}, OvisOCR3~\cite{ovisocr3}, Xiaomi-OCR-0~\cite{xiaomiocr0}, and Qianfan-OCR~\cite{qianfanocr}.
Section~\ref{sec:overall} compares both OpenOCRv2 pipelines with the eight dedicated OCR systems (Table~\ref{tab:public-overall}), and Section~\ref{sec:vlm-comparison} compares OpenOCRv2 and PP-OCRv6 Medium with the VLMs (Table~\ref{tab:vlm-overall}).

\begin{table}[htbp]
\centering\small
\caption{Settings of OpenOCRv2 and the eight dedicated OCR systems.}
\label{tab:eval-configs}
\begin{tabularx}{\textwidth}{lY}
\toprule
Model & Configuration \\
\midrule
OpenOCRv2 AR & OpenOCRv2-Det with the AR recognizer. Detection canvas $1600\times1600$, recognition batch 32. \\
OpenOCRv2 CTC & The same OpenOCRv2 detector with the CTC recognizer and the same pipeline settings. \\
\midrule
OpenOCR-MLT~\cite{scriptmoe} & Version 0.5.3. PP-OCRv6 Medium detector and ScriptMoE FP32 recognizer with default routing. \\
OpenOCR~\cite{openocr} & Version 0.1.5 of the Python package in server mode. RepViT detector and SVTRv2 recognizer for Chinese and English. Recognition batch 6. \\
PP-OCRv6 Medium~\cite{ppocrv6} & Medium detection and recognition models. Detection maximum side 1280 and recognition batch 4. Orientation classification and document unwarping are disabled. \\
Surya~\cite{surya} & Version 0.17.1 with its detection and recognition checkpoints. Engine-sorted lines and character-derived word boxes. Math mode is disabled. \\
docTR~\cite{doctr} & DBNet ResNet-50 detector and CRNN VGG16-BN recognizer. Latin vocabulary and native word boxes. \\
EasyOCR~\cite{easyocr} & CRAFT detector and language-specific recognition packs with greedy decoding. \\
CnOCR~\cite{cnocr} & CnSTD DB detector with ShuffleNetV2 and a DenseNet-GRU recognizer. Chinese and English vocabulary. \\
Tesseract~\cite{tesseract} & Native LSTM OCR with page segmentation and language packs. Supplied recognition crops use raw-line mode. \\
\bottomrule
\end{tabularx}
\end{table}

\paragraph{Metrics.} We adopt a unified lexicon-free end-to-end protocol for the ICDAR datasets and use the official task-level evaluators for CC-OCR and OCRBench v2. The benchmark-level aggregation rules are specified below. The ICDAR Series Benchmark counts a prediction as correct when its polygon IoU with a ground-truth region exceeds $0.5$ and the two transcriptions match case-insensitively, pools the counts within each dataset into precision, recall, and Hmean, and averages the five dataset Hmeans. CC-OCR uses the official multiset evaluator and averages the 23 subset Micro F1 scores, and OCRBench v2 uses the official score of each task and averages the 2,000 sample scores. We also report normalized substring edit similarity (NSES), which measures how much of the ground-truth text a system recovers. Let $p_i$ be the normalized prediction for image $i$ and $r_{ij}$ its $j$th ground-truth string among $m_i$. The string score and the reported score are
\begin{equation}
 s_{ij}=1-\frac{\min_{u\in\operatorname{Substr}(p_i)}\Lev(r_{ij},u)}{|r_{ij}|},
 \qquad
 \operatorname{NSES}=\frac{100}{N}\sum_{i=1}^{N}\frac{1}{m_i}\sum_{j=1}^{m_i}s_{ij},
\label{eq:nses}
\end{equation}
where $\operatorname{Substr}(p_i)$ contains all contiguous substrings of the prediction and $\Lev$ is the character-level Levenshtein distance. NSES measures text coverage independently of geometry and reading order, so it complements the primary metrics. Appendix~\ref{app:protocol} gives the full protocol.

\paragraph{Inference speed.} For OpenOCRv2 and the eight dedicated OCR systems, we measure GPU latency on an NVIDIA RTX 3090 and CPU latency on an Intel Xeon Gold 6326, with four physical CPU cores assigned to each process. CPU measurements run sequentially on the same four cores. Detection and recognition use ten images from each of the 34 applicable tasks, giving 340 images, and crop recognition uses 100 English text crops from the OCRBench v2 Subset. All systems and both devices use the same samples. Images are processed one at a time, and each system keeps its weights, preprocessing, and internal recognition batch size fixed across devices. Neural models use FP32 for these measurements, and Tesseract uses its native CPU implementation. For each inference mode, we perform ten warm-up calls and three timed passes. Images are decoded and question-specified regions are cropped before timing. Subsequent preprocessing, device transfers, OCR inference, and output conversion are included. CUDA is synchronized immediately before and after each GPU call, and we report mean latency per image or supplied crop.

\begin{table}[htbp]
\centering\small
\setlength{\tabcolsep}{3pt}
\renewcommand{\arraystretch}{1.07}
\caption{Overall comparison on three public benchmarks. All scores range from 0 to 100. ICDAR averages five dataset Hmeans, CC-OCR averages 23 subset Micro F1 scores, and OCRBench v2 averages 2,000 sample scores. NSES averages eligible images. GPU latency measures detection and recognition on an NVIDIA RTX 3090. Lower latency is better and \texttt{/} denotes an unavailable GPU measurement.}
\label{tab:public-overall}
\begin{tabular*}{\textwidth}{@{\extracolsep{\fill}}lccccccc@{}}
\toprule
Model & \multicolumn{2}{c}{ICDAR Series} & \multicolumn{2}{c}{CC-OCR} & \multicolumn{2}{c}{OCRBench v2 Subset} & Detection + recognition \\
\cmidrule(lr){2-3}\cmidrule(lr){4-5}\cmidrule(lr){6-7}\cmidrule(lr){8-8}
 & Hmean & NSES & Micro F1 & NSES & Task mean & NSES & GPU (ms/image) $\downarrow$ \\
\midrule
OpenOCRv2 AR & \textbf{56.07} & \textbf{93.22} & \textbf{78.11} & \textbf{90.94} & \textbf{72.80} & \textbf{89.11} & 452.88 \\
OpenOCRv2 CTC & 55.51 & 92.86 & 76.75 & 90.09 & 71.16 & 88.62 & 256.39 \\
\midrule
OpenOCR-MLT & 47.63 & 88.48 & 71.60 & 78.33 & 59.92 & 84.09 & 2262.02 \\
OpenOCR & 44.27 & 81.83 & 55.67 & 73.62 & 56.91 & 81.84 & 139.64 \\
PP-OCRv6 Medium & 44.60 & 89.26 & 67.67 & 75.19 & 67.09 & 86.75 & 902.26 \\
Surya & 15.93 & 81.20 & 62.47 & 67.10 & 52.82 & 77.27 & 1351.97 \\
docTR & 37.60 & 77.89 & 38.93 & 52.11 & 45.76 & 69.18 & 75.54 \\
EasyOCR & 24.51 & 70.89 & 38.69 & 56.99 & 40.26 & 67.66 & 329.09 \\
CnOCR & 29.90 & 66.83 & 37.13 & 55.58 & 36.73 & 64.78 & 201.46 \\
Tesseract & 12.68 & 59.09 & 24.67 & 42.91 & 33.15 & 57.73 & / \\
\bottomrule
\end{tabular*}
\end{table}

\subsection{Overall Comparison}
\label{sec:overall}

\begin{figure}[t]
\centering
\includegraphics[width=\textwidth]{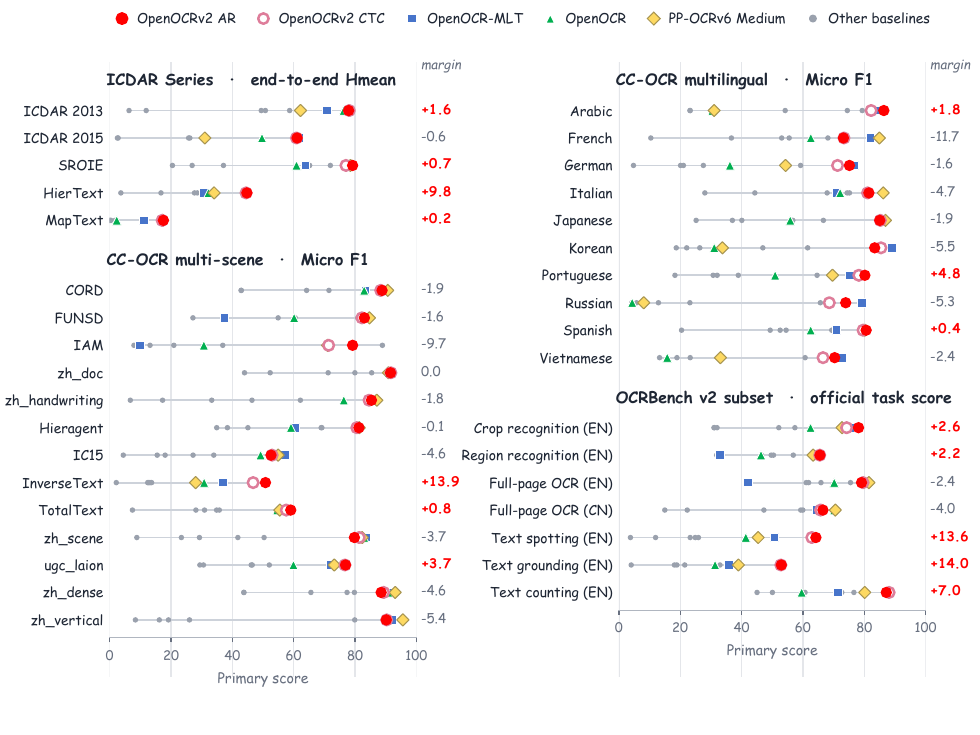}
\caption{\textbf{Primary scores on all 35 tasks.} Each row shows the scores of both OpenOCRv2 pipelines and other dedicated OCR systems on one task. The number on the right is the margin of OpenOCRv2 AR over the strongest baseline on that task.}
\label{fig:pertask}
\end{figure}

In the dedicated OCR comparison, OpenOCRv2 obtains the highest overall score on all three sets of benchmarks (Table~\ref{tab:public-overall}). The AR pipeline exceeds the strongest baseline by 8.44 points on ICDAR, 6.52 on CC-OCR, and 5.71 on OCRBench v2, and the CTC pipeline stays within 1.7 points of AR. OpenOCR-MLT is the strongest baseline on ICDAR and CC-OCR, and PP-OCRv6 Medium is the strongest baseline on OCRBench v2. Compared with OpenOCR, the earlier system of the same toolkit, the AR pipeline raises the three overall scores by 11.8 to 22.4 points. The two OpenOCRv2 pipelines also obtain the two highest NSES on every benchmark.
This lead comes from consistent accuracy across tasks (Figure~\ref{fig:pertask}). AR obtains the best score on 13 of the 35 tasks, more than any other system, and AR and CTC each rank in the top three on 29 tasks. Each baseline, in contrast, is strong on part of the benchmarks but falls far behind elsewhere. PP-OCRv6 Medium drops on Arabic, Korean, and Russian, OpenOCR-MLT on English forms, handwriting, and full-page OCR, and OpenOCR on languages other than Chinese and English. As a result, AR trails the best system on each task by about 2.1 points on average, whereas every baseline trails by 11 points or more.

\subsection{End-to-End Text Spotting on the ICDAR Series Benchmark}
\label{sec:detectioneval}

\begin{figure}[t]
\centering
\includegraphics[width=\textwidth]{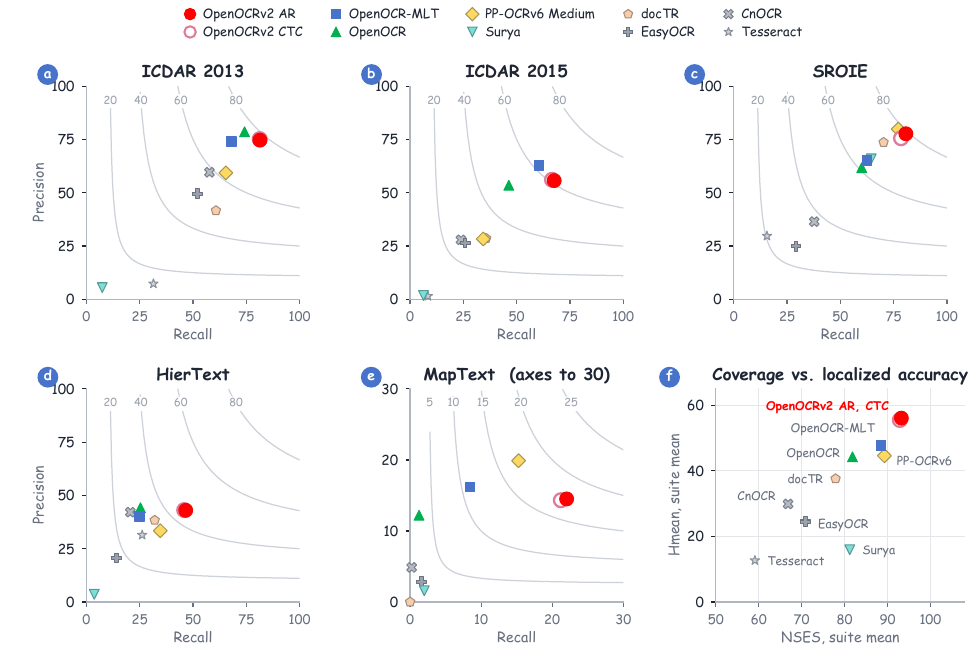}
\caption{\textbf{End-to-end precision and recall on the ICDAR Series Benchmark.} (a) to (e) Precision against recall on the five datasets, with grey curves of constant Hmean. (f) Benchmark-level Hmean against NSES.}
\label{fig:icdar}
\end{figure}

OpenOCRv2 leads four of the five ICDAR datasets in the dedicated OCR comparison, and its margin is largest on the dense text of HierText, where AR exceeds the strongest baseline by 9.8 points (Table~\ref{tab:icdar}). The gain comes from recall (Figure~\ref{fig:icdar}). AR finds more correct regions than any baseline on all five datasets, and its recall exceeds the best baseline by 3.6 to 11.9 points. Figure~\ref{fig:icdar}f shows that coverage alone does not guarantee a high localized score. A system can recover most of the ground-truth text and still score low when its regions and transcriptions must match the ground truth one by one, as Surya does with 81.20 NSES and 15.93 Hmean. OpenOCRv2 obtains both the highest NSES and the highest Hmean.

\begin{table}[htbp]
\centering\small
\setlength{\tabcolsep}{3pt}
\renewcommand{\arraystretch}{1.07}
\caption{ICDAR Series Benchmark under the unified lexicon-free end-to-end protocol. Parentheses give image counts. MapText denotes the TW25 test subset. NSES uses 496 eligible images for ICDAR 2015 and all images in the other datasets.}
\label{tab:icdar}
\begin{tabular*}{\textwidth}{@{\extracolsep{\fill}}lcccccccccc@{}}
\toprule
Model & \multicolumn{2}{c}{ICDAR 2013 (233)} & \multicolumn{2}{c}{ICDAR 2015 (500)} & \multicolumn{2}{c}{SROIE (360)} & \multicolumn{2}{c}{HierText (1634)} & \multicolumn{2}{c}{MapText (166)} \\
\cmidrule(lr){2-3}\cmidrule(lr){4-5}\cmidrule(lr){6-7}\cmidrule(lr){8-9}\cmidrule(lr){10-11}
 & Hmean & NSES & Hmean & NSES & Hmean & NSES & Hmean & NSES & Hmean & NSES \\
\midrule
OpenOCRv2 AR & 77.88 & \textbf{96.91} & 61.08 & \textbf{94.58} & \textbf{79.19} & \textbf{98.99} & \textbf{44.72} & \textbf{94.90} & \textbf{17.49} & \textbf{54.96} \\
OpenOCRv2 CTC & \textbf{78.10} & 96.82 & 60.88 & 94.29 & 77.02 & 98.81 & 44.45 & 94.50 & 17.10 & 54.08 \\
\midrule
OpenOCR-MLT & 70.86 & 90.61 & \textbf{61.64} & 90.80 & 63.77 & 96.51 & 30.80 & 91.46 & 11.08 & 31.81 \\
OpenOCR & 76.32 & 93.32 & 49.65 & 86.05 & 60.90 & 96.85 & 32.20 & 83.03 & 2.28 & 8.72 \\
PP-OCRv6 Medium & 62.21 & 94.78 & 31.02 & 90.51 & 78.49 & 98.86 & 34.03 & 91.17 & 17.27 & 38.21 \\
Surya & 6.30 & 77.37 & 2.75 & 70.74 & 65.19 & 98.59 & 3.64 & 86.92 & 1.76 & 23.82 \\
docTR & 49.41 & 73.67 & 31.75 & 72.83 & 71.94 & 98.43 & 34.89 & 83.41 & 0.00 & 0.00 \\
EasyOCR & 50.76 & 85.07 & 26.12 & 71.45 & 26.87 & 83.63 & 16.72 & 71.06 & 2.06 & 20.12 \\
CnOCR & 58.65 & 85.81 & 25.72 & 59.20 & 37.09 & 88.81 & 27.64 & 68.01 & 0.41 & 3.62 \\
Tesseract & 11.90 & 55.35 & 2.52 & 40.97 & 20.45 & 88.13 & 28.55 & 64.03 & 0.00 & 6.92 \\
\bottomrule
\end{tabular*}
\end{table}

\begin{figure}[p]
\centering
\includegraphics[width=\textwidth]{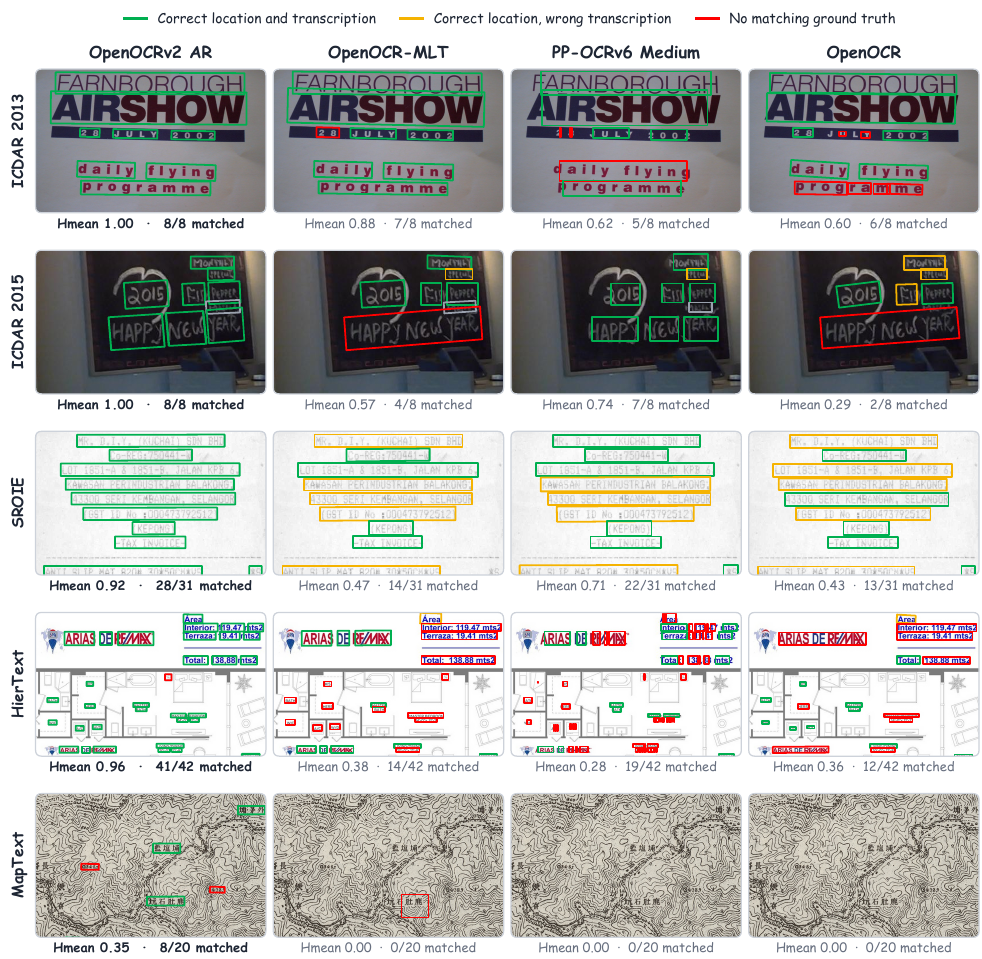}
\caption{\textbf{Qualitative comparison on the ICDAR Series Benchmark.} Each row shows the same crop of one test image with the regions predicted by OpenOCRv2 AR and the three baselines with the highest Hmean on this benchmark. Colors follow the end-to-end matching rule. The text under each image gives the Hmean of the full image and the number of matched ground-truth regions.}
\label{fig:qualitative}
\end{figure}

Figure~\ref{fig:qualitative} shows one test image from each dataset. OpenOCRv2 AR separates adjacent words on posters and signs, reads the small labels of a floor plan, and finds place names on a historical map on which the three baselines return no correct region. The baselines often locate a text line but merge its words into one region or misread a few characters, which the end-to-end protocol counts as errors.

\subsection{Multi-Scene and Multilingual Reading on CC-OCR}
\label{sec:robustness}

In the dedicated OCR comparison, OpenOCRv2 is the only system that is strong on both CC-OCR tracks (Table~\ref{tab:cc-tracks}). PP-OCRv6 Medium comes close on the multi-scene track and OpenOCR-MLT on the multilingual track, but each trails AR by more than 11 points on the other track. The gap widens under the metrics that weight every image equally, and on the multilingual track AR exceeds OpenOCR-MLT by 6.2 points in Macro F1 and 10.0 points in NSES. At the subset level, AR leads the curved and inverse scene text of TotalText and InverseText and the web images of ugc\_laion, and it obtains the highest NSES on 11 of the 13 multi-scene subsets and on all ten languages. Appendix~\ref{app:results} reports every subset.

\begin{table}[htbp]
\centering\small
\setlength{\tabcolsep}{3pt}
\renewcommand{\arraystretch}{1.07}
\caption{CC-OCR text reading tracks. Micro F1 and Macro F1 are official subset scores averaged equally within each track. NSES averages eligible images. The multi-scene track has 13 subsets and the multilingual track has ten.}
\label{tab:cc-tracks}
\begin{tabular*}{\textwidth}{@{\extracolsep{\fill}}lcccccc@{}}
\toprule
Model & \multicolumn{3}{c}{Multi-scene (2,750 images)} & \multicolumn{3}{c}{Multilingual (1,500 images)} \\
\cmidrule(lr){2-4}\cmidrule(lr){5-7}
 & Micro F1 & Macro F1 & NSES & Micro F1 & Macro F1 & NSES \\
\midrule
OpenOCRv2 AR & \textbf{77.45} & \textbf{77.53} & \textbf{91.12} & \textbf{78.98} & \textbf{74.66} & \textbf{90.62} \\
OpenOCRv2 CTC & 76.43 & 76.30 & 90.30 & 77.16 & 73.62 & 89.71 \\
\midrule
OpenOCR-MLT & 66.06 & 64.29 & 77.08 & 78.80 & 68.42 & 80.63 \\
OpenOCR & 66.04 & 64.43 & 80.91 & 42.20 & 40.45 & 60.24 \\
PP-OCRv6 Medium & 76.02 & 74.62 & 80.74 & 56.82 & 52.52 & 65.01 \\
Surya & 58.95 & 58.43 & 63.42 & 67.05 & 53.47 & 73.85 \\
docTR & 41.58 & 38.16 & 52.87 & 35.47 & 30.74 & 50.73 \\
EasyOCR & 33.10 & 30.41 & 49.31 & 45.95 & 48.21 & 71.06 \\
CnOCR & 43.67 & 41.04 & 58.57 & 28.62 & 26.73 & 50.10 \\
Tesseract & 26.44 & 23.40 & 37.67 & 22.37 & 21.42 & 52.52 \\
\bottomrule
\end{tabular*}
\end{table}

\subsection{Recognition and Localization Tasks on OCRBench v2}
\label{sec:recognitioneval}

OpenOCRv2 leads five of the seven OCRBench v2 tasks in the dedicated OCR comparison (Table~\ref{tab:ocrbench-main}). The largest margins appear on text spotting, grounding, and counting, where both pipelines exceed every baseline by 7 to 14 points. These tasks depend on finding every word in the image, so they reflect the same recall advantage as the ICDAR results. AR also leads crop recognition, which isolates the recognizer, and region recognition.

\begin{table}[htbp]
\centering\small
\setlength{\tabcolsep}{3pt}
\renewcommand{\arraystretch}{1.07}
\caption{Official task scores on the OCRBench v2 Subset. Parentheses give sample counts. Crop recognition uses supplied text crops without detection. Region recognition first extracts the region specified in the question. The mean averages the 2,000 sample scores.}
\label{tab:ocrbench-main}
\begin{tabular*}{\textwidth}{@{\extracolsep{\fill}}lcccccccc@{}}
\toprule
Model & \shortstack{Crop rec.\\EN (800)} & \shortstack{Region rec.\\EN (200)} & \shortstack{Page OCR\\EN (200)} & \shortstack{Page OCR\\CN (200)} & \shortstack{Spotting\\EN (200)} & \shortstack{Grounding\\EN (200)} & \shortstack{Counting\\EN (200)} & \shortstack{Mean\\(2,000)} \\
\midrule
OpenOCRv2 AR & \textbf{78.13} & \textbf{65.54} & 79.11 & 66.52 & \textbf{64.23} & \textbf{52.96} & 87.17 & \textbf{72.80} \\
OpenOCRv2 CTC & 74.25 & 65.48 & 79.60 & 65.75 & 62.89 & 52.80 & \textbf{88.10} & 71.16 \\
\midrule
OpenOCR-MLT & 75.50 & 32.87 & 42.09 & 64.34 & 50.67 & 35.78 & 71.47 & 59.92 \\
OpenOCR & 62.50 & 46.32 & 70.21 & 70.20 & 41.38 & 31.37 & 59.58 & 56.91 \\
PP-OCRv6 Medium & 72.75 & 63.33 & \textbf{81.50} & \textbf{70.55} & 45.40 & 38.97 & 80.14 & 67.09 \\
Surya & 57.38 & 56.86 & 79.00 & 59.29 & 11.96 & 18.90 & 72.66 & 52.82 \\
docTR & 52.13 & 49.66 & 75.51 & 14.97 & 25.93 & 32.96 & 50.05 & 45.76 \\
EasyOCR & 31.00 & 46.48 & 61.84 & 47.27 & 24.89 & 21.47 & 76.62 & 40.26 \\
CnOCR & 32.00 & 31.88 & 61.07 & 59.96 & 23.24 & 18.11 & 45.05 & 36.73 \\
Tesseract & 31.13 & 50.40 & 65.88 & 22.28 & 3.76 & 4.01 & 60.69 & 33.15 \\
\bottomrule
\end{tabular*}
\end{table}

\subsection{Autoregressive and CTC Recognition}
\label{sec:arctc}

\begin{figure}[t]
\centering
\includegraphics[width=\textwidth]{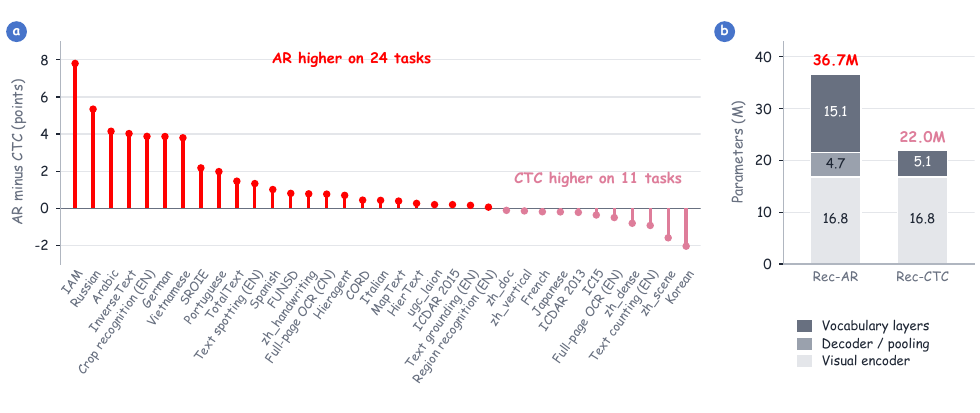}
\caption{\textbf{Autoregressive and CTC recognition.} (a) Difference between the primary scores of the AR and CTC pipelines on the 35 tasks. (b) Parameters of the two recognizers by component.}
\label{fig:arctc}
\end{figure}

The two recognizers trade accuracy for size (Figure~\ref{fig:arctc}). AR scores higher on 24 of the 35 tasks, and its largest gains, 4 to 8 points, appear on handwriting, inverse scene text, and languages such as Russian and Arabic, where autoregressive decoding conditions each character on the characters already read. With 22.0M parameters, CTC differs from the 36.7M-parameter AR recognizer by less than one point on 21 tasks and decodes in a single forward pass.
Figure~\ref{fig:arctc}b shows where the size difference comes from. Both recognizers spend 16.8M parameters on the visual encoder, and the token embedding and output projection of the AR decoder add 15.1M for the multilingual vocabulary. With the 9.4M detector, the CTC pipeline has 31.4M parameters, fewer than the 34.5M of PP-OCRv6 Medium~\cite{ppocrv6}, and it still exceeds PP-OCRv6 Medium on all three overall scores.

\subsection{Inference Speed}
\label{sec:speed}

Table~\ref{tab:inference-speed} reports the latency of both OpenOCRv2 pipelines and the eight dedicated OCR systems. On the RTX 3090, the CTC pipeline takes 256.39\,ms per image, compared with 452.88\,ms for AR, reducing latency by 43.4\%. This corresponds to 3.90 and 2.21 images per second, respectively, with detection, crop extraction, recognition, and output conversion included.
In a separate FP32 measurement on the same 340 images, the shared OpenOCRv2 detector averages 153.16\,ms per image on an RTX 3090. This interval includes image preprocessing, device transfers, detector inference, and polygon decoding.

\begin{table}[htbp]
\centering\small
\caption{Mean inference latency in milliseconds on an NVIDIA RTX 3090 GPU and an Intel Xeon Gold 6326 CPU. Params denotes the total detector and recognizer parameters in millions. Detection and recognition use 340 images, and crop recognition uses 100 text crops. Each latency averages three timed passes after warm-up. Bold marks the lowest latency in each column, and \texttt{/} denotes an unavailable value.}
\label{tab:inference-speed}
\setlength{\tabcolsep}{5pt}
\begin{tabular*}{\textwidth}{@{\extracolsep{\fill}}lccccc@{}}
\toprule
 & & \multicolumn{2}{c}{Detection + recognition} & \multicolumn{2}{c}{Crop recognition} \\
\cmidrule(lr){3-4}\cmidrule(lr){5-6}
Model & Params (M) & GPU & CPU & GPU & CPU \\
\midrule
OpenOCRv2 AR & 46.02 & 452.88 & 3464.19 & 22.87 & 45.86 \\
OpenOCRv2 CTC & 31.34 & 256.39 & 3117.65 & 10.31 & 33.83 \\
\midrule
OpenOCR-MLT & 63.18 & 2262.02 & 14541.42 & 28.28 & 77.24 \\
OpenOCR & 24.09 & 139.64 & 3598.03 & 9.21 & 45.56 \\
PP-OCRv6 Medium & 34.60 & 902.26 & 1285.49 & 98.39 & 24.75 \\
Surya & 757.85 & 1351.97 & 18620.93 & 117.02 & 782.91 \\
docTR & 41.22 & 75.54 & 1056.47 & 2.34 & 11.28 \\
EasyOCR & / & 329.09 & 3112.35 & 5.57 & 8.51 \\
CnOCR & 6.13 & 201.46 & 361.62 & 33.25 & 2.73 \\
Tesseract & / & / & 893.98 & / & 17.27 \\
\bottomrule
\end{tabular*}
\end{table}

For supplied text crops, CTC takes 10.31\,ms on GPU and 33.83\,ms on CPU, compared with 22.87 and 45.86\,ms for AR. CTC reduces recognition latency by 54.9\% on GPU and 26.2\% on CPU. CTC thus offers a smaller, faster recognizer, while AR achieves higher overall accuracy.
Appendix~\ref{app:speed} provides the latency for each benchmark and the detailed runtime settings.

\subsection{Comparison with VLMs}
\label{sec:vlm-comparison}

We compare both OpenOCRv2 pipelines and the dedicated OCR baseline PP-OCRv6 Medium with seven VLMs on the same three benchmark splits. We use each model's released weights and score its outputs with the evaluators in Section~\ref{sec:setup}. The VLMs receive task-specific prompts for recognition and localization. We also measure single-image latency on an RTX 3090 using the same 340 images as in Table~\ref{tab:inference-speed}. Qwen4-35B-A3B was evaluated for accuracy using a separate hardware configuration, so its latency is unavailable under the common timing protocol on a single NVIDIA RTX 3090. Appendix~\ref{app:vlm-comparison} gives the prompts, task settings, and detailed results.

\begin{table}[htbp]
\centering\small
\setlength{\tabcolsep}{3pt}
\caption{Accuracy and detection plus recognition latency on the three public benchmarks. All scores range from 0 to 100. Latency is the mean for 340 images on a single NVIDIA RTX 3090. Bold marks the best available value in each column. \texttt{/} denotes an unavailable value.}
\label{tab:vlm-overall}
\begin{tabular*}{\textwidth}{@{\extracolsep{\fill}}lccccccc@{}}
\toprule
Model & \multicolumn{2}{c}{ICDAR Series} & \multicolumn{2}{c}{CC-OCR} & \multicolumn{2}{c}{OCRBench v2 Subset} & GPU latency \\
\cmidrule(lr){2-3}\cmidrule(lr){4-5}\cmidrule(lr){6-7}
 & Hmean & NSES & Micro F1 & NSES & Task mean & NSES & (ms/image) \\
\midrule
OpenOCRv2 AR & 56.07 & \textbf{93.22} & \textbf{78.11} & 90.94 & 72.80 & 89.11 & 452.88 \\
OpenOCRv2 CTC & 55.51 & 92.86 & 76.75 & 90.09 & 71.16 & 88.62 & \textbf{256.39} \\
PP-OCRv6 Medium~\cite{ppocrv6} & 44.60 & 89.26 & 67.67 & 75.19 & 67.09 & 86.75 & 902.26 \\
\midrule
Qwen4-35B-A3B~\cite{qwen4-35ba3b} & 59.25 & 92.08 & 76.35 & \textbf{92.30} & 71.36 & \textbf{89.93} & \texttt{/} \\
\midrule
HunyuanOCR-1.5~\cite{hunyuanocr15} & \textbf{60.89} & 91.62 & 68.11 & 88.23 & 74.76 & 87.93 & 14047.74 \\
PaddleOCR-VL-1.8~\cite{paddleocrvl18} & 44.52 & 84.67 & 68.34 & 85.21 & 71.52 & 87.41 & 13668.77 \\
MiniCPM-OCR 1.0~\cite{minicpmocr10} & \texttt{/} & \texttt{/} & 76.16 & 85.77 & \texttt{/} & \texttt{/} & 28264.42 \\
OvisOCR3~\cite{ovisocr3} & 45.07 & 88.78 & 62.56 & 86.71 & \textbf{76.08} & 87.33 & 36539.23 \\
Xiaomi-OCR-0~\cite{xiaomiocr0} & 2.84 & 61.53 & 77.66 & 85.66 & 55.29 & 88.13 & 44062.07 \\
Qianfan-OCR~\cite{qianfanocr} & 6.31 & 63.92 & 51.73 & 89.08 & 57.29 & 84.39 & 26570.27 \\
\bottomrule
\end{tabular*}
\end{table}

OpenOCRv2 AR achieves the highest CC-OCR Micro F1 at 78.11 and the highest ICDAR Series NSES at 93.22. The AR and CTC pipelines take 452.88\,ms and 256.39\,ms per image, respectively. Among VLMs, PaddleOCR-VL-1.8 has the lowest measured VLM latency at 13.67\,s per image. AR and CTC process images at 30.2 and 53.3 times its rate, respectively. The two pipelines return text regions and transcriptions with 46.02M and 31.34M parameters. Their compact detector and recognizer suit applications with tight memory and latency budgets. The larger language decoders and sequential output generation of the VLMs make low-latency deployment more demanding on resource-constrained edge devices.

\section{Open-Source Toolkit}
\label{sec:toolkit}

OpenOCRv2 is released in the OpenOCR toolkit~\cite{openocr} at \url{https://github.com/Topdu/OpenOCR}, and the evaluated detector and recognizers are hosted at \url{https://huggingface.co/Yesianrohn/OpenOCRv2}. Each model bundle contains the architecture and preprocessing configurations, the character dictionary, and, for the detector, the contour basis, so the weights work as complete components.

The inference interface supports full-image OCR, text detection alone, and recognition of supplied crops. Each recognized region keeps its polygon and confidence alongside its transcription, so an application can use the text alone or keep the spatial information for document processing. AR and CTC share one recognition interface, so an application switches the recognizer without other changes, and batch processing groups crops of compatible shapes and returns the results in their original order.

The training configurations and dataset interfaces support adaptation to new domains. A user can fine-tune recognition on new crop and transcription pairs or detection on domain-specific polygons, and the two tasks adapt separately. The toolkit also provides Python inference and model export for local execution on CPU and CUDA, where CTC exports as a single forward graph and AR exports visual encoding and the decoding step separately.

\section{Related Work}
\label{sec:related}

\paragraph{Text detection and recognition.} Detection methods have progressed from direct box prediction~\cite{textboxes,east} to segmentation-based localization~\cite{textsnake,psenet,pan,craft,dbnet}. Compact contour representations model irregular text geometry~\cite{abcnet,fcenet,lranet}, and Transformer-based detectors formulate localization as instance prediction~\cite{testr,dptextdetr}. Recognition has developed from recurrent visual models with CTC~\cite{ctc,crnn,svtr} to rectification, attention, and visual Transformers~\cite{rare,nrtr,parseq,trocr,qiao2020seed,yang2025ipad,ccdplus}. Character relationship modeling and contextual parallel decoding combine visual and linguistic evidence~\cite{abinet,cppd}, and SVTRv2~\cite{svtrv2} shows that a strong visual encoder makes CTC competitive. Text spotters such as Mask TextSpotter~\cite{masktextspotter}, SPTSv2~\cite{sptsv2}, SwinTextSpotter v2~\cite{swintextspotterv2}, TSDT~\cite{tsdt}, OmniParser V2~\cite{omniparserv2}, LRANet++~\cite{lranetpp} and SPaTS~\cite{spats} connect localization and recognition in one model, whereas OpenOCRv2 keeps the two tasks as independently configurable components.

\paragraph{Training data for OCR.} Synthetic datasets such as MJSynth~\cite{mjsynth} and SynthText enable large-scale training with controlled text content and appearance~\cite{synthtext}. COCO-Text~\cite{cocotext}, TextOCR~\cite{textocr}, and Union14M~\cite{union14m} broaden the coverage of text in real images, and Total-Text~\cite{totaltext}, CTW1500~\cite{ctw1500}, MLT2019~\cite{mlt2019}, LSVT~\cite{lsvt}, and ReCTS~\cite{rects} add curved, multilingual, and Chinese scene text with different annotation units and polygon conventions. Recent work studies diffusion-based synthesis~\cite{textssr,textriro}, realistic rendering~\cite{flowtranslator,idspect}, and self-evolving annotation~\cite{unionst}. Our data engine labels real unlabeled images with several annotators and builds the supervision of each task from their agreement.

\section{Conclusion}
Building on OpenOCR, OpenOCRv2 further advances the performance of general OCR through large-scale data construction, model integration and enhancement. Its data engine aligns heterogeneous annotations by text instance and builds separate supervision for localization and transcription. The detector adopts the low-rank contour design of Prism, while the AR and CTC recognizers build on the visual modeling of SVTR and SVTRv2. These models are further optimized to improve accuracy. The two pipelines outperform eight dedicated OCR systems on multiple public benchmarks, maintaining high accuracy across scene text, documents, and multilingual text. The released models and the modular toolkit offer a solid foundation for application development, domain adaptation, and future OCR research.

\bibliographystyle{unsrtnat}
\bibliography{refs}

\appendix

\section{Acknowledgments}

We especially thank Pinxuan Chen, Jiyu Zhuang, Jinzheng Li, Yuanjie Chen, and Yanzhang Cheng for their contributions to data and infrastructure. And we sincerely thank every member of the OpenOCR team for their dedication, participation, and contributions. This work would not have been possible without their collective efforts and support.

\section{Evaluation Protocol}
\label{app:protocol}

\paragraph{Primary metrics.} The ICDAR Series Benchmark uses a unified lexicon-free end-to-end protocol. A prediction is correct when its polygon IoU with a ground-truth region is strictly greater than $0.5$ and the transcriptions match under the common case-insensitive rule with boundary-punctuation handling. Regions are matched one to one, ignored ground-truth regions are excluded, and predictions mostly covered by ignored regions are left uncounted. Precision and recall pool the region counts within each dataset, their harmonic mean gives the dataset Hmean, and the benchmark score is the equal mean of the five dataset Hmeans. CC-OCR uses the official word-level or character-level multiset evaluator. Micro F1 pools matched, predicted, and labeled units within each subset, Macro F1 averages the per-image F1 within each subset, and both are averaged equally over subsets.

OCRBench v2 keeps the official score of each selected task. Crop recognition uses substring matching against the accepted answers when the answer is shorter than five words and normalized edit similarity with a $0.5$ cutoff otherwise, and 84 of the 800 crops require case-sensitive comparison. Region and full-page recognition use the equal mean of BLEU, METEOR, token-set F1, and one minus normalized edit distance. Spotting uses the mean per-image end-to-end Hmean with rectangular boxes at an IoU above $0.5$, grounding uses the mean box IoU, and counting uses the prescribed count-regression or exact-match rule. The overall score averages all 2,000 sample scores, so crop recognition carries four times the weight of each 200-sample task. Tasks that need word boxes use the native word boxes of a system when it provides them, and otherwise each recognized line is split at whitespace and the word positions are interpolated within the line region, which is also how the OpenOCRv2 pipelines produce word boxes.

\paragraph{NSES.} In Eq.~(\ref{eq:nses}), $\operatorname{Substr}(p_i)$ includes all contiguous substrings and the empty string, $\Lev$ has unit edit costs, $m_i$ counts the valid ground-truth strings of image $i$, and $N$ counts the eligible images. An empty prediction scores zero on every valid string. Normalization handles character width, case, selected punctuation variants, and task-specific whitespace, and the same scoring rule applies to every system. The ground-truth strings follow the available annotation granularity (Table~\ref{tab:nses-counts}). ICDAR uses the transcription of each region that is not ignored, CC-OCR uses the whitespace-separated fragments of the released text, and OCRBench v2 uses the supplied crop answer, the reference lines, or the box transcriptions according to the task, with crop recognition taking the best score over the accepted answers. Grounding and counting output boxes or counts and therefore have no NSES. Because each ground-truth string selects its own best substring, NSES measures text coverage and is read together with the primary metrics.

\begin{table}[htbp]
\centering\small
\caption{NSES ground-truth strings and denominators. Images without a valid normalized ground-truth string are excluded from NSES and remain part of the primary evaluation.}
\label{tab:nses-counts}
\begin{tabularx}{\textwidth}{lrrY}
\toprule
Benchmark & Eligible images & Strings & String unit \\
\midrule
ICDAR Series & 2,889 / 2,893 & 192,711 & Transcription of a region that is not ignored \\
CC-OCR & 4,244 / 4,250 & 101,952 & Released text fragment \\
OCRBench v2 text tasks & 1,600 / 1,600 & 12,152 & Crop answer, reference line, or box transcription \\
\bottomrule
\end{tabularx}
\end{table}

\section{Complete Results}
\label{app:results}

Together with Table~\ref{tab:icdar}, this appendix reports all 350 primary task scores and all 330 applicable NSES values for the two OpenOCRv2 pipelines and the eight dedicated OCR systems. Table~\ref{tab:icdar-pr} gives the end-to-end precision and recall on the ICDAR Series Benchmark, Tables~\ref{tab:cc-doc} to~\ref{tab:cc-lang2} cover the 23 CC-OCR subsets, and Tables~\ref{tab:ocrbench-text} to~\ref{tab:ocrbench-spatial} cover the OCRBench v2 tasks with their score components and task groups.

\begin{table}[htbp]
\centering\small
\setlength{\tabcolsep}{3pt}
\renewcommand{\arraystretch}{1.07}
\caption{End-to-end precision (P) and recall (R) under the same ICDAR protocol. Values pool the region counts within each dataset.}
\label{tab:icdar-pr}
\begin{tabular*}{\textwidth}{@{\extracolsep{\fill}}lcccccccccc@{}}
\toprule
Model & \multicolumn{2}{c}{ICDAR 2013} & \multicolumn{2}{c}{ICDAR 2015} & \multicolumn{2}{c}{SROIE} & \multicolumn{2}{c}{HierText} & \multicolumn{2}{c}{MapText} \\
\cmidrule(lr){2-3}\cmidrule(lr){4-5}\cmidrule(lr){6-7}\cmidrule(lr){8-9}\cmidrule(lr){10-11}
 & P & R & P & R & P & R & P & R & P & R \\
\midrule
OpenOCRv2 AR & 74.69 & \textbf{81.37} & 55.71 & \textbf{67.60} & 77.69 & \textbf{80.76} & 43.01 & \textbf{46.56} & 14.51 & \textbf{22.03} \\
OpenOCRv2 CTC & 75.17 & 81.28 & 56.08 & 66.59 & 75.59 & 78.50 & 43.11 & 45.87 & 14.32 & 21.22 \\
\midrule
OpenOCR-MLT & 74.15 & 67.85 & \textbf{62.86} & 60.47 & 65.09 & 62.50 & 40.30 & 24.92 & 16.19 & 8.43 \\
OpenOCR & \textbf{78.61} & 74.16 & 53.50 & 46.32 & 61.76 & 60.05 & \textbf{44.24} & 25.31 & 12.21 & 1.26 \\
PP-OCRv6 Medium & 59.32 & 65.39 & 28.32 & 34.28 & \textbf{79.90} & 77.13 & 33.44 & 34.65 & \textbf{19.89} & 15.26 \\
Surya & 5.49 & 7.40 & 1.76 & 6.26 & 65.90 & 64.50 & 3.63 & 3.65 & 1.58 & 1.99 \\
docTR & 41.64 & 60.73 & 28.61 & 35.68 & 73.66 & 70.30 & 38.35 & 32.00 & 0.00 & 0.00 \\
EasyOCR & 49.52 & 52.05 & 26.39 & 25.85 & 24.91 & 29.17 & 20.65 & 14.04 & 2.86 & 1.61 \\
CnOCR & 59.62 & 57.72 & 27.93 & 23.83 & 36.44 & 37.76 & 42.15 & 20.56 & 4.86 & 0.21 \\
Tesseract & 7.34 & 31.42 & 1.48 & 8.33 & 29.72 & 15.59 & 31.45 & 26.14 & 0.00 & 0.00 \\
\bottomrule
\end{tabular*}
\end{table}

\begin{table}[htbp]
\centering\small
\setlength{\tabcolsep}{3pt}
\renewcommand{\arraystretch}{1.07}
\caption{CC-OCR document text subsets. F1 denotes official Micro F1. Parentheses give image counts. Released subset identifiers are retained.}
\label{tab:cc-doc}
\begin{tabular*}{\textwidth}{@{\extracolsep{\fill}}lcccccccccc@{}}
\toprule
Model & \multicolumn{2}{c}{\shortstack{CORD\\(100)}} & \multicolumn{2}{c}{\shortstack{FUNSD\\(50)}} & \multicolumn{2}{c}{\shortstack{IAM\\(50)}} & \multicolumn{2}{c}{\shortstack{zh\_doc\\(100)}} & \multicolumn{2}{c}{\shortstack{zh\_handwriting\\(50)}} \\
\cmidrule(lr){2-3}\cmidrule(lr){4-5}\cmidrule(lr){6-7}\cmidrule(lr){8-9}\cmidrule(lr){10-11}
 & F1 & NSES & F1 & NSES & F1 & NSES & F1 & NSES & F1 & NSES \\
\midrule
OpenOCRv2 AR & 88.79 & \textbf{99.20} & 83.03 & 98.65 & 79.19 & 94.20 & 91.56 & \textbf{96.94} & 85.33 & \textbf{92.69} \\
OpenOCRv2 CTC & 88.35 & 99.18 & 82.22 & 98.66 & 71.38 & 92.39 & \textbf{91.67} & 96.28 & 84.55 & 90.58 \\
\midrule
OpenOCR-MLT & 83.36 & 98.46 & 37.36 & 96.95 & 9.77 & 88.87 & 91.55 & 94.57 & 85.26 & 83.88 \\
OpenOCR & 82.97 & 98.20 & 60.14 & 97.70 & 30.71 & 82.48 & 90.97 & 91.87 & 76.34 & 71.71 \\
PP-OCRv6 Medium & \textbf{90.65} & 98.40 & \textbf{84.68} & 98.67 & 71.03 & 90.62 & 90.86 & 94.32 & \textbf{87.08} & 88.68 \\
Surya & 71.48 & 97.99 & 84.61 & \textbf{98.70} & \textbf{88.90} & \textbf{95.81} & 85.40 & 89.72 & 62.17 & 60.07 \\
docTR & 88.41 & 98.51 & 80.86 & 97.75 & 36.85 & 81.12 & 43.95 & 33.61 & 17.24 & 13.83 \\
EasyOCR & 42.83 & 77.17 & 27.13 & 83.26 & 7.90 & 59.57 & 71.21 & 71.96 & 33.26 & 32.72 \\
CnOCR & 64.18 & 92.77 & 54.91 & 90.61 & 13.15 & 63.52 & 79.93 & 80.19 & 46.38 & 44.19 \\
Tesseract & 42.91 & 46.64 & 60.49 & 89.50 & 20.91 & 68.27 & 52.31 & 46.51 & 6.73 & 6.08 \\
\bottomrule
\end{tabular*}
\end{table}

\begin{table}[htbp]
\centering\small
\setlength{\tabcolsep}{3pt}
\renewcommand{\arraystretch}{1.07}
\caption{CC-OCR scene text subsets. F1 denotes official Micro F1. Parentheses give image counts. The IC15 subset has 496 eligible images for NSES.}
\label{tab:cc-scene}
\begin{tabular*}{\textwidth}{@{\extracolsep{\fill}}lcccccccccc@{}}
\toprule
Model & \multicolumn{2}{c}{\shortstack{Hieragent\\(100)}} & \multicolumn{2}{c}{\shortstack{IC15\\(500)}} & \multicolumn{2}{c}{\shortstack{InverseText\\(500)}} & \multicolumn{2}{c}{\shortstack{TotalText\\(300)}} & \multicolumn{2}{c}{\shortstack{zh\_scene\\(450)}} \\
\cmidrule(lr){2-3}\cmidrule(lr){4-5}\cmidrule(lr){6-7}\cmidrule(lr){8-9}\cmidrule(lr){10-11}
 & F1 & NSES & F1 & NSES & F1 & NSES & F1 & NSES & F1 & NSES \\
\midrule
OpenOCRv2 AR & 81.25 & \textbf{95.74} & 52.59 & \textbf{94.65} & \textbf{50.78} & \textbf{82.54} & \textbf{59.03} & \textbf{90.72} & 79.77 & \textbf{84.94} \\
OpenOCRv2 CTC & 80.55 & 95.51 & 52.95 & 94.41 & 46.75 & 80.68 & 57.56 & 89.92 & 81.36 & 83.62 \\
\midrule
OpenOCR-MLT & 60.59 & 91.56 & \textbf{57.20} & 90.64 & 36.89 & 40.13 & 58.22 & 62.32 & \textbf{83.47} & 79.49 \\
OpenOCR & 59.10 & 87.03 & 49.20 & 85.92 & 30.80 & 63.50 & 54.64 & 80.16 & 82.92 & 75.82 \\
PP-OCRv6 Medium & \textbf{81.36} & 92.62 & 54.90 & 90.62 & 28.01 & 50.41 & 55.47 & 72.07 & 82.32 & 80.90 \\
Surya & 69.17 & 90.81 & 18.07 & 70.68 & 13.15 & 41.85 & 34.84 & 60.81 & 29.26 & 38.28 \\
docTR & 68.94 & 88.99 & 33.92 & 72.85 & 12.70 & 37.76 & 35.73 & 63.74 & 23.37 & 13.16 \\
EasyOCR & 34.89 & 74.16 & 15.48 & 53.98 & 12.39 & 34.50 & 28.10 & 56.44 & 41.77 & 29.72 \\
CnOCR & 45.05 & 74.47 & 27.18 & 59.36 & 13.66 & 45.56 & 30.91 & 58.96 & 50.33 & 41.12 \\
Tesseract & 38.38 & 65.97 & 4.43 & 40.12 & 2.14 & 29.87 & 7.42 & 42.12 & 8.84 & 11.18 \\
\bottomrule
\end{tabular*}
\end{table}

\begin{table}[htbp]
\centering\small
\setlength{\tabcolsep}{3pt}
\renewcommand{\arraystretch}{1.07}
\caption{CC-OCR user-generated content subsets. F1 denotes official Micro F1. Parentheses give image counts. The subsets cover web images, dense Chinese text, and vertical Chinese text.}
\label{tab:cc-ugc}
\begin{tabular*}{\textwidth}{@{\extracolsep{\fill}}lcccccc@{}}
\toprule
Model & \multicolumn{2}{c}{\shortstack{ugc\_laion\\(400)}} & \multicolumn{2}{c}{\shortstack{zh\_dense\\(50)}} & \multicolumn{2}{c}{\shortstack{zh\_vertical\\(100)}} \\
\cmidrule(lr){2-3}\cmidrule(lr){4-5}\cmidrule(lr){6-7}
 & F1 & NSES & F1 & NSES & F1 & NSES \\
\midrule
OpenOCRv2 AR & \textbf{76.88} & \textbf{96.69} & 88.50 & \textbf{93.22} & 90.16 & \textbf{97.55} \\
OpenOCRv2 CTC & 76.68 & 96.63 & 89.30 & 92.93 & 90.30 & 97.19 \\
\midrule
OpenOCR-MLT & 71.93 & 90.06 & 91.16 & 91.35 & 92.08 & 96.27 \\
OpenOCR & 59.91 & 90.27 & 90.82 & 88.96 & 90.03 & 87.89 \\
PP-OCRv6 Medium & 73.21 & 92.27 & \textbf{93.07} & 93.12 & \textbf{95.58} & 95.27 \\
Surya & 52.04 & 76.65 & 77.37 & 78.05 & 79.88 & 75.44 \\
docTR & 46.46 & 77.47 & 43.76 & 37.92 & 8.38 & 4.85 \\
EasyOCR & 30.57 & 64.02 & 65.60 & 57.33 & 19.16 & 14.89 \\
CnOCR & 46.13 & 81.49 & 79.77 & 74.27 & 16.18 & 14.48 \\
Tesseract & 29.40 & 58.66 & 43.73 & 32.64 & 26.01 & 17.48 \\
\bottomrule
\end{tabular*}
\end{table}

\begin{table}[htbp]
\centering\small
\setlength{\tabcolsep}{3pt}
\renewcommand{\arraystretch}{1.07}
\caption{CC-OCR multilingual subsets from Arabic to Japanese. Each subset contains 150 images. F1 denotes official Micro F1. Both primary scores and NSES are reported for all models.}
\label{tab:cc-lang1}
\begin{tabular*}{\textwidth}{@{\extracolsep{\fill}}lcccccccccc@{}}
\toprule
Model & \multicolumn{2}{c}{\shortstack{Arabic\\(150)}} & \multicolumn{2}{c}{\shortstack{French\\(150)}} & \multicolumn{2}{c}{\shortstack{German\\(150)}} & \multicolumn{2}{c}{\shortstack{Italian\\(150)}} & \multicolumn{2}{c}{\shortstack{Japanese\\(150)}} \\
\cmidrule(lr){2-3}\cmidrule(lr){4-5}\cmidrule(lr){6-7}\cmidrule(lr){8-9}\cmidrule(lr){10-11}
 & F1 & NSES & F1 & NSES & F1 & NSES & F1 & NSES & F1 & NSES \\
\midrule
OpenOCRv2 AR & \textbf{86.38} & \textbf{88.15} & 73.20 & \textbf{94.47} & 75.16 & \textbf{92.03} & 81.50 & \textbf{92.79} & 85.05 & \textbf{84.59} \\
OpenOCRv2 CTC & 82.23 & 84.47 & 73.39 & 94.14 & 71.29 & 91.95 & 81.07 & 92.46 & 85.24 & 83.09 \\
\midrule
OpenOCR-MLT & 84.58 & 85.46 & 82.07 & 82.33 & \textbf{76.79} & 65.09 & 71.13 & 86.48 & 86.26 & 69.15 \\
OpenOCR & 30.54 & 18.87 & 62.55 & 86.18 & 36.19 & 83.67 & 72.15 & 86.52 & 55.88 & 48.82 \\
PP-OCRv6 Medium & 31.05 & 19.05 & \textbf{84.93} & 88.39 & 54.32 & 87.47 & \textbf{86.18} & 88.43 & \textbf{86.91} & 76.37 \\
Surya & 79.34 & 81.52 & 68.14 & 77.60 & 59.23 & 73.56 & 75.17 & 80.06 & 66.67 & 54.59 \\
docTR & 23.25 & 17.50 & 55.52 & 72.11 & 27.54 & 71.73 & 74.42 & 79.38 & 25.17 & 24.86 \\
EasyOCR & 74.47 & 74.95 & 53.07 & 75.11 & 20.10 & 76.44 & 67.89 & 80.39 & 56.70 & 45.51 \\
CnOCR & 23.16 & 16.29 & 36.69 & 68.64 & 21.04 & 69.67 & 44.32 & 72.84 & 40.07 & 37.25 \\
Tesseract & 54.22 & 54.73 & 10.41 & 55.07 & 4.76 & 55.10 & 28.02 & 61.70 & 37.01 & 30.23 \\
\bottomrule
\end{tabular*}
\end{table}

\begin{table}[htbp]
\centering\small
\setlength{\tabcolsep}{3pt}
\renewcommand{\arraystretch}{1.07}
\caption{CC-OCR multilingual subsets from Korean to Vietnamese. Each subset contains 150 images. F1 denotes official Micro F1. Portuguese and Vietnamese each have 149 eligible images for NSES.}
\label{tab:cc-lang2}
\begin{tabular*}{\textwidth}{@{\extracolsep{\fill}}lcccccccccc@{}}
\toprule
Model & \multicolumn{2}{c}{\shortstack{Korean\\(150)}} & \multicolumn{2}{c}{\shortstack{Portuguese\\(150)}} & \multicolumn{2}{c}{\shortstack{Russian\\(150)}} & \multicolumn{2}{c}{\shortstack{Spanish\\(150)}} & \multicolumn{2}{c}{\shortstack{Vietnamese\\(150)}} \\
\cmidrule(lr){2-3}\cmidrule(lr){4-5}\cmidrule(lr){6-7}\cmidrule(lr){8-9}\cmidrule(lr){10-11}
 & F1 & NSES & F1 & NSES & F1 & NSES & F1 & NSES & F1 & NSES \\
\midrule
OpenOCRv2 AR & 83.39 & \textbf{86.88} & \textbf{80.20} & \textbf{95.64} & 73.94 & \textbf{86.82} & \textbf{80.60} & \textbf{93.75} & 70.35 & \textbf{91.14} \\
OpenOCRv2 CTC & 85.43 & 85.26 & 78.22 & 95.24 & 68.60 & 86.78 & 79.59 & 93.38 & 66.55 & 90.38 \\
\midrule
OpenOCR-MLT & \textbf{88.93} & 71.83 & 75.39 & 91.00 & \textbf{79.20} & 86.01 & 70.89 & 86.79 & \textbf{72.72} & 82.25 \\
OpenOCR & 31.08 & 20.97 & 50.93 & 86.71 & 4.35 & 13.15 & 62.53 & 88.46 & 15.78 & 69.32 \\
PP-OCRv6 Medium & 33.77 & 21.42 & 69.64 & 93.19 & 8.12 & 13.04 & 80.22 & 89.32 & 33.10 & 73.72 \\
Surya & 61.54 & 55.93 & 64.61 & 86.05 & 65.69 & 70.03 & 69.39 & 77.43 & 60.72 & 81.89 \\
docTR & 26.37 & 19.03 & 38.93 & 77.44 & 5.77 & 11.95 & 54.51 & 74.70 & 23.25 & 58.79 \\
EasyOCR & 46.92 & 58.80 & 30.74 & 80.43 & 23.15 & 69.58 & 52.58 & 80.32 & 33.89 & 69.11 \\
CnOCR & 22.11 & 16.34 & 32.04 & 74.90 & 4.22 & 11.98 & 49.32 & 75.43 & 13.26 & 57.89 \\
Tesseract & 18.70 & 30.06 & 18.28 & 66.98 & 12.90 & 52.35 & 20.43 & 61.21 & 18.92 & 57.93 \\
\bottomrule
\end{tabular*}
\end{table}

\begin{table}[htbp]
\centering\small
\setlength{\tabcolsep}{3pt}
\renewcommand{\arraystretch}{1.07}
\caption{OCRBench v2 tasks with transcription targets. Score is the official task metric. Crop recognition uses 800 supplied text crops without detection. Each other task has 200 samples. Region recognition first extracts the question-specified region.}
\label{tab:ocrbench-text}
\begin{tabular*}{\textwidth}{@{\extracolsep{\fill}}lcccccccccc@{}}
\toprule
Model & \multicolumn{2}{c}{\shortstack{Crop rec. EN\\(800)}} & \multicolumn{2}{c}{\shortstack{Region rec. EN\\(200)}} & \multicolumn{2}{c}{\shortstack{Page OCR EN\\(200)}} & \multicolumn{2}{c}{\shortstack{Page OCR CN\\(200)}} & \multicolumn{2}{c}{\shortstack{Spotting EN\\(200)}} \\
\cmidrule(lr){2-3}\cmidrule(lr){4-5}\cmidrule(lr){6-7}\cmidrule(lr){8-9}\cmidrule(lr){10-11}
 & Score & NSES & Score & NSES & Score & NSES & Score & NSES & Score & NSES \\
\midrule
OpenOCRv2 AR & \textbf{78.13} & \textbf{94.02} & \textbf{65.54} & 91.64 & 79.11 & 98.18 & 66.52 & \textbf{87.43} & \textbf{64.23} & \textbf{59.55} \\
OpenOCRv2 CTC & 74.25 & 93.14 & 65.48 & \textbf{91.75} & 79.60 & \textbf{98.56} & 65.75 & 86.94 & 62.89 & 59.10 \\
\midrule
OpenOCR-MLT & 75.50 & 93.53 & 32.87 & 79.62 & 42.09 & 85.39 & 64.34 & 84.15 & 50.67 & 49.42 \\
OpenOCR & 62.50 & 88.08 & 46.32 & 70.28 & 70.21 & 96.20 & 70.20 & 86.39 & 41.38 & 49.57 \\
PP-OCRv6 Medium & 72.75 & 92.59 & 63.33 & 86.57 & \textbf{81.50} & 98.41 & \textbf{70.55} & 86.89 & 45.40 & 51.80 \\
Surya & 57.38 & 80.99 & 56.86 & 77.16 & 79.00 & 97.22 & 59.29 & 75.68 & 11.96 & 44.16 \\
docTR & 52.13 & 81.61 & 49.66 & 64.93 & 75.51 & 95.23 & 14.97 & 24.06 & 25.93 & 42.78 \\
EasyOCR & 31.00 & 65.04 & 46.48 & 81.13 & 61.84 & 90.86 & 47.27 & 68.23 & 24.89 & 40.94 \\
CnOCR & 32.00 & 64.05 & 31.88 & 61.68 & 61.07 & 86.75 & 59.96 & 75.55 & 23.24 & 38.09 \\
Tesseract & 31.13 & 56.86 & 50.40 & 71.99 & 65.88 & 83.28 & 22.28 & 52.98 & 3.76 & 26.15 \\
\bottomrule
\end{tabular*}
\end{table}

\begin{table}[htbp]
\centering\small
\setlength{\tabcolsep}{3pt}
\renewcommand{\arraystretch}{1.07}
\caption{Official composite-score components for English region recognition and English full-page OCR. Each task has 200 samples. The task score is the equal mean of BLEU, METEOR, token-set F1, and normalized edit similarity.}
\label{tab:ocrbench-components-en}
\begin{tabular*}{\textwidth}{@{\extracolsep{\fill}}lcccccccc@{}}
\toprule
Model & \multicolumn{4}{c}{Region recognition EN} & \multicolumn{4}{c}{Full-page OCR EN} \\
\cmidrule(lr){2-5}\cmidrule(lr){6-9}
 & BLEU & METEOR & F1 & $1-\mathrm{NED}$ & BLEU & METEOR & F1 & $1-\mathrm{NED}$ \\
\midrule
OpenOCRv2 AR & 43.51 & \textbf{65.50} & \textbf{69.30} & 83.86 & 66.19 & 82.26 & 84.04 & 83.93 \\
OpenOCRv2 CTC & \textbf{43.89} & 65.12 & 68.82 & \textbf{84.09} & 66.67 & 83.06 & 84.03 & 84.66 \\
\midrule
OpenOCR-MLT & 6.09 & 23.76 & 29.36 & 72.28 & 21.63 & 33.18 & 41.56 & 71.99 \\
OpenOCR & 28.00 & 44.61 & 48.28 & 64.37 & 54.36 & 69.15 & 72.98 & 84.34 \\
PP-OCRv6 Medium & 42.65 & 64.03 & 67.11 & 79.53 & \textbf{70.62} & \textbf{83.77} & \textbf{84.29} & \textbf{87.32} \\
Surya & 42.27 & 57.22 & 58.87 & 69.06 & 66.75 & 82.23 & 82.82 & 84.22 \\
docTR & 40.31 & 49.82 & 51.12 & 57.38 & 60.75 & 78.85 & 79.07 & 83.38 \\
EasyOCR & 24.38 & 45.88 & 48.97 & 66.68 & 40.62 & 63.96 & 65.90 & 76.90 \\
CnOCR & 13.96 & 28.28 & 34.73 & 50.54 & 46.03 & 59.47 & 65.96 & 72.83 \\
Tesseract & 37.36 & 50.17 & 50.83 & 63.22 & 51.88 & 67.61 & 67.55 & 76.50 \\
\bottomrule
\end{tabular*}
\end{table}

\begin{table}[htbp]
\centering\small
\setlength{\tabcolsep}{3pt}
\renewcommand{\arraystretch}{1.07}
\caption{Official composite-score components for Chinese full-page OCR on 200 samples. F1 denotes token-set F1. The four components average to the primary task score in Table~\ref{tab:ocrbench-text}.}
\label{tab:ocrbench-components-cn}
\begin{tabular*}{\textwidth}{@{\extracolsep{\fill}}lcccc@{}}
\toprule
Model & \multicolumn{4}{c}{Full-page OCR CN} \\
\cmidrule(lr){2-5}
 & BLEU & METEOR & F1 & $1-\mathrm{NED}$ \\
\midrule
OpenOCRv2 AR & 48.84 & 71.15 & \textbf{87.51} & 58.57 \\
OpenOCRv2 CTC & 48.05 & 70.07 & 86.39 & 58.51 \\
\midrule
OpenOCR-MLT & 47.32 & 67.34 & 83.94 & 58.77 \\
OpenOCR & 56.90 & 73.12 & 86.33 & \textbf{64.44} \\
PP-OCRv6 Medium & \textbf{57.55} & \textbf{74.09} & 86.93 & 63.62 \\
Surya & 44.19 & 63.66 & 76.22 & 53.09 \\
docTR & 5.15 & 15.10 & 21.43 & 18.20 \\
EasyOCR & 29.02 & 49.93 & 62.53 & 47.60 \\
CnOCR & 45.10 & 62.63 & 76.51 & 55.59 \\
Tesseract & 3.97 & 21.21 & 35.61 & 28.34 \\
\bottomrule
\end{tabular*}
\end{table}

\begin{table}[htbp]
\centering\small
\setlength{\tabcolsep}{3pt}
\renewcommand{\arraystretch}{1.07}
\caption{OCRBench v2 grounding, counting, and task groups. Grounding uses box IoU. Spotting groups use end-to-end Hmean. Word counting uses the official count-regression score and character counting uses exact match. Parentheses give sample counts. NSES does not apply to grounding or counting.}
\label{tab:ocrbench-spatial}
\begin{tabular*}{\textwidth}{@{\extracolsep{\fill}}lcccccc@{}}
\toprule
Model & \multicolumn{1}{c}{\shortstack{Grounding\\(200)}} & \multicolumn{1}{c}{\shortstack{Counting\\(200)}} & \multicolumn{1}{c}{\shortstack{Word spotting\\(146)}} & \multicolumn{1}{c}{\shortstack{Line spotting\\(54)}} & \multicolumn{1}{c}{\shortstack{Word count\\(101)}} & \multicolumn{1}{c}{\shortstack{Char. count\\(99)}} \\
\cmidrule(lr){2-2}\cmidrule(lr){3-3}\cmidrule(lr){4-4}\cmidrule(lr){5-5}\cmidrule(lr){6-6}\cmidrule(lr){7-7}
 & IoU & Score & Hmean & Hmean & Score & Score \\
\midrule
OpenOCRv2 AR & \textbf{52.96} & 87.17 & \textbf{62.22} & \textbf{69.64} & 79.55 & \textbf{94.95} \\
OpenOCRv2 CTC & 52.80 & \textbf{88.10} & 61.10 & 67.75 & \textbf{81.38} & \textbf{94.95} \\
\midrule
OpenOCR-MLT & 35.78 & 71.47 & 47.37 & 59.60 & 49.44 & 93.94 \\
OpenOCR & 31.37 & 59.58 & 44.96 & 31.72 & 52.63 & 66.67 \\
PP-OCRv6 Medium & 38.97 & 80.14 & 40.44 & 58.82 & 70.58 & 89.90 \\
Surya & 18.90 & 72.66 & 4.13 & 33.14 & 65.67 & 79.80 \\
docTR & 32.96 & 50.05 & 24.92 & 28.67 & 70.40 & 29.29 \\
EasyOCR & 21.47 & 76.62 & 24.61 & 25.64 & 69.55 & 83.84 \\
CnOCR & 18.11 & 45.05 & 22.92 & 24.11 & 47.62 & 42.42 \\
Tesseract & 4.01 & 60.69 & 2.04 & 8.43 & 49.88 & 71.72 \\
\bottomrule
\end{tabular*}
\end{table}

\section{Additional Inference Speed Results}
\label{app:speed}

Table~\ref{tab:speed-benchmarks} reports detection and recognition latency separately for each benchmark. The measurements use the same systems, devices, and timing protocol as the main experiment in Section~\ref{sec:speed}.

\paragraph{Sampling and aggregation.} Each of the 34 detection-and-recognition tasks contributes ten images. Each selected image is processed once in each of three timed passes, giving 1,020 calls for each measured configuration. The 100 supplied text crops give 300 recognition calls. Latency is the arithmetic mean over the timed calls. The overall detection-and-recognition latency in Table~\ref{tab:inference-speed} averages the 340 sampled images with equal weight.

\paragraph{Runtime settings.} OpenOCRv2, OpenOCR, Surya, docTR, and EasyOCR use PyTorch. OpenOCR-MLT and PP-OCRv6 Medium use ONNX Runtime, CnOCR combines a PyTorch detector with an ONNX Runtime recognizer, and Tesseract uses its native library. For GPU measurements, PP-OCRv6 Medium uses the CUDA execution provider with cuDNN algorithm search set to \texttt{DEFAULT}. Recognition batches contain up to 32 crops for OpenOCRv2, 6 for OpenOCR, 4 for PP-OCRv6 Medium, 16 for Surya, 32 for docTR, 8 for CnOCR, and 1 for OpenOCR-MLT. OpenOCRv2 processes these crops in micro-batches of 8, and EasyOCR keeps its width-based crop grouping and language-specific recognizers.

\begin{table}[htbp]
\centering\small
\caption{Detection and recognition latency by benchmark in milliseconds per image. Params denotes the total detector and recognizer parameters in millions. The samples contain 50 ICDAR Series images, 230 CC-OCR images, and 60 OCRBench v2 images. CPU measurements use four physical cores. \texttt{/} denotes an unavailable value.}
\label{tab:speed-benchmarks}
\setlength{\tabcolsep}{3pt}
\begin{tabular*}{\textwidth}{@{\extracolsep{\fill}}lccccccc@{}}
\toprule
 & & \multicolumn{2}{c}{ICDAR Series} & \multicolumn{2}{c}{CC-OCR} & \multicolumn{2}{c}{OCRBench v2} \\
\cmidrule(lr){3-4}\cmidrule(lr){5-6}\cmidrule(lr){7-8}
Model & Params (M) & GPU & CPU & GPU & CPU & GPU & CPU \\
\midrule
OpenOCRv2 AR & 46.02 & 475.12 & 3505.58 & 429.19 & 3250.71 & 525.12 & 4248.06 \\
OpenOCRv2 CTC & 31.34 & 253.53 & 3172.84 & 252.09 & 2975.42 & 275.28 & 3616.91 \\
\midrule
OpenOCR-MLT & 63.18 & 2440.38 & 13132.37 & 2231.79 & 16598.08 & 2229.24 & 7831.75 \\
OpenOCR & 24.09 & 101.13 & 1955.08 & 117.50 & 2471.25 & 256.62 & 9286.44 \\
PP-OCRv6 Medium & 34.60 & 1072.44 & 1389.81 & 845.69 & 1096.44 & 977.28 & 1923.26 \\
Surya & 757.85 & 1375.39 & 20249.42 & 1279.65 & 17455.87 & 1609.66 & 21729.94 \\
docTR & 41.22 & 72.80 & 1025.93 & 69.77 & 957.82 & 99.96 & 1460.11 \\
EasyOCR & / & 314.54 & 3331.45 & 336.27 & 3417.40 & 313.72 & 1760.44 \\
CnOCR & 6.13 & 178.98 & 332.87 & 190.76 & 345.91 & 261.22 & 445.83 \\
Tesseract & / & / & 2103.23 & / & 668.20 & / & 751.77 \\
\bottomrule
\end{tabular*}
\end{table}

\section{Detailed Comparison with VLMs}
\label{app:vlm-comparison}

\subsection{Model and Task Settings}
\label{app:vlm-settings}

We use released checkpoints without task-specific fine-tuning. The settings for OpenOCRv2 and PP-OCRv6 Medium follow Table~\ref{tab:eval-configs}. The six OCR-specialized VLMs use Transformers 5.25.0 with BF16 weights, greedy decoding, and the model processor. We run Qwen4-35B-A3B with llama.cpp at temperature zero. We disable thinking in the chat template for models that expose this option. Table~\ref{tab:vlm-model-settings} identifies the checkpoints.

\begin{table}[htbp]
\centering\small
\caption{Checkpoints used for the VLM comparison.}
\label{tab:vlm-model-settings}
\begin{tabular}{@{}ll@{}}
\toprule
Model & Hugging Face repository \\
\midrule
Qwen4-35B-A3B & \nolinkurl{Qwen/Qwen4-35B-A3B} \\
HunyuanOCR-1.5 & \nolinkurl{tencent/HunyuanOCR} \\
PaddleOCR-VL-1.8 & \nolinkurl{PaddlePaddle/PaddleOCR-VL-1.8} \\
MiniCPM-OCR 1.0 & \nolinkurl{openbmb/MiniCPM-OCR-1.0} \\
OvisOCR3 & \nolinkurl{ATH-MaaS/OvisOCR3} \\
Xiaomi-OCR-0 & \nolinkurl{xiaomi-research/Xiaomi-OCR-0} \\
Qianfan-OCR & \nolinkurl{baidu/Qianfan-OCR} \\
\bottomrule
\end{tabular}
\end{table}

\paragraph{Task inputs and outputs.} On the ICDAR Series Benchmark, the input is the full image and the requested output is a set of text regions and transcriptions at the dataset's annotation granularity. On CC-OCR, we use full-image text reading. PaddleOCR-VL-1.8 uses its spotting mode and we concatenate the region transcriptions for scoring. On OCRBench v2, the model directly reads supplied crops for crop recognition and the question-specified crop for fine-grained recognition. Full-page OCR asks for the page transcription in reading order. Spotting asks for localized transcriptions. The grounding and counting tasks use either the benchmark question or results derived from the localized text, as detailed below.

\paragraph{Prompt templates.} The shared transcription and spotting prompts are listed below. The unit in the spotting prompt is \texttt{word} or \texttt{text line} according to the task. The bracketed reference in a grounding prompt is filled with text taken from the benchmark question.

\begin{quote}\small
\textbf{Transcription.} Read all visible text in the image in reading order. Preserve the original characters, case, punctuation, and wording. Output only the transcription in plain text.

\textbf{Spotting.} Locate and transcribe every readable \{unit\} in this image, in reading order. Return only a JSON array, one record per \{unit\}, with the fields ``bbox'' and ``text''. Use \texttt{[x\_min,y\_min,x\_max,y\_max]} for the bounding box and normalize x and y independently to integers from 0 to 1000. Example: \texttt{[\{"bbox":[21,42,171,88],"text":"example"\}]}.

\textbf{OvisOCR3 grounding.} Locate every visible region corresponding to this requested reference in the image. Return only a JSON array of records with ``bbox'' and ``reference''. Use normalized \texttt{[x\_min,y\_min,x\_max,y\_max]} integer coordinates in \texttt{[0,1000)}. Reference: \{reference\}.
\end{quote}

\paragraph{Model-specific prompts.} HunyuanOCR-1.5 uses Chinese instructions equivalent to ``Extract the text from the image'' for transcription and ``Detect and recognize all text lines, reading top to bottom and left to right. Return a JSON array with a normalized \texttt{box} in \texttt{[0,1000]} and the recognized \texttt{text} for each line'' for spotting. PaddleOCR-VL-1.8 uses \texttt{OCR:} for crop recognition and \texttt{Spotting:} for localized outputs, including full-page reading. MiniCPM-OCR 1.0 uses \texttt{Text Recognition:} for transcription. Xiaomi-OCR-0 uses \texttt{Extract the text in the image.} for crop and fine-grained recognition. OvisOCR3 uses the checkpoint files \texttt{prompts/plain\_ocr.txt} for transcription and \texttt{prompts/word\_spotting.txt} for word spotting. Line spotting uses the shared template. Qwen4-35B-A3B, Xiaomi-OCR-0, and Qianfan-OCR receive the original question for text grounding and counting. The remaining requests follow the shared templates. For HunyuanOCR-1.5 and PaddleOCR-VL-1.8, we derive grounding or counting responses from the localized text.

\paragraph{Decoding and output conversion.} We allow up to 256 new tokens for crop and region recognition, 8,192 for full-image transcription, and 12,288 for spotting. The direct grounding and counting requests use 128 tokens for Xiaomi-OCR-0 and Qianfan-OCR, and 256 and 128 tokens, respectively, for Qwen4-35B-A3B. OvisOCR3 grounding uses up to 256 tokens. We parse PaddleOCR-VL-1.8's location tokens and Qianfan-OCR's structured region lists. We convert region outputs to each benchmark's coordinate convention and apply the word-level adaptation rules in Appendix~\ref{app:protocol} when a word-level task receives line regions. PaddleOCR-VL-1.8 doubles both image dimensions for spotting when the longer side is below 1,500 pixels. Its image processor limits the input area to 1,605,632 pixels for spotting and 1,003,520 for transcription.

\subsection{Results by Dataset and Task}
\label{app:vlm-results}

Tables~\ref{tab:vlm-icdar} and~\ref{tab:vlm-icdar-pr} give the scores for the five ICDAR competition datasets. Tables~\ref{tab:vlm-cc-tracks} to~\ref{tab:vlm-cc-language} give the CC-OCR track and subset scores, and Table~\ref{tab:vlm-ocrbench} gives the seven OCRBench v2 task scores. We calculate NSES on the same labeled text as in Appendix~\ref{app:protocol}. MiniCPM-OCR 1.0 covers the four OCRBench v2 recognition tasks in this evaluation. On those 1,400 samples, it scores 76.15 with 93.32 NSES. The overall OCRBench v2 scores in Table~\ref{tab:vlm-overall} use all 2,000 samples for the primary metric and the 1,600 eligible samples for NSES.

\begin{table}[htbp]
\centering\small
\setlength{\tabcolsep}{3pt}
\caption{Scores on the five ICDAR Series datasets. Each cell gives Hmean and NSES, in that order. \texttt{/} denotes an unavailable score.}
\label{tab:vlm-icdar}
\begin{tabular*}{\textwidth}{@{\extracolsep{\fill}}lccccc@{}}
\toprule
Model & ICDAR 2013 & ICDAR 2015 & SROIE & HierText & MapText \\
\midrule
OpenOCRv2 AR & 77.88\,/\,96.91 & 61.08\,/\,94.58 & 79.19\,/\,98.99 & 44.72\,/\,94.90 & 17.49\,/\,54.96 \\
OpenOCRv2 CTC & 78.10\,/\,96.82 & 60.88\,/\,94.29 & 77.02\,/\,98.81 & 44.45\,/\,94.50 & 17.10\,/\,54.08 \\
PP-OCRv6 Medium & 62.21\,/\,94.78 & 31.02\,/\,90.51 & 78.49\,/\,98.86 & 34.03\,/\,91.17 & 17.27\,/\,38.21 \\
\midrule
Qwen4-35B-A3B & 86.88\,/\,97.01 & 69.58\,/\,95.57 & 69.71\,/\,96.79 & 46.71\,/\,91.66 & 23.39\,/\,68.76 \\
HunyuanOCR-1.5 & 83.30\,/\,97.92 & 63.91\,/\,92.47 & 86.78\,/\,99.43 & 40.74\,/\,91.19 & 29.72\,/\,67.59 \\
PaddleOCR-VL-1.8 & 77.91\,/\,95.29 & 16.14\,/\,87.44 & 85.94\,/\,96.74 & 31.04\,/\,84.43 & 11.59\,/\,37.70 \\
MiniCPM-OCR 1.0 & \texttt{/} & \texttt{/} & \texttt{/} & \texttt{/} & \texttt{/} \\
OvisOCR3 & 86.16\,/\,96.29 & 59.53\,/\,87.25 & 39.54\,/\,98.27 & 35.97\,/\,90.28 & 4.13\,/\,47.50 \\
Xiaomi-OCR-0 & 10.50\,/\,94.62 & 0.31\,/\,87.61 & 3.29\,/\,93.14 & 0.08\,/\,44.51 & 0.00\,/\,36.14 \\
Qianfan-OCR & 23.96\,/\,79.66 & 3.48\,/\,59.24 & 3.40\,/\,50.78 & 0.66\,/\,70.64 & 0.04\,/\,18.19 \\
\bottomrule
\end{tabular*}
\end{table}

\begin{table}[htbp]
\centering\small
\setlength{\tabcolsep}{3pt}
\caption{End-to-end precision and recall on the five ICDAR Series datasets. Each cell gives precision and recall, in that order. \texttt{/} denotes an unavailable score.}
\label{tab:vlm-icdar-pr}
\begin{tabular*}{\textwidth}{@{\extracolsep{\fill}}lccccc@{}}
\toprule
Model & ICDAR 2013 & ICDAR 2015 & SROIE & HierText & MapText \\
\midrule
OpenOCRv2 AR & 74.69\,/\,81.37 & 55.71\,/\,67.60 & 77.69\,/\,80.76 & 43.01\,/\,46.56 & 14.51\,/\,22.03 \\
OpenOCRv2 CTC & 75.17\,/\,81.28 & 56.08\,/\,66.59 & 75.59\,/\,78.50 & 43.11\,/\,45.87 & 14.32\,/\,21.22 \\
PP-OCRv6 Medium & 59.32\,/\,65.39 & 28.32\,/\,34.28 & 79.90\,/\,77.13 & 33.44\,/\,34.65 & 19.89\,/\,15.26 \\
\midrule
Qwen4-35B-A3B & 86.10\,/\,87.67 & 66.23\,/\,73.28 & 73.29\,/\,66.47 & 48.77\,/\,44.82 & 18.40\,/\,32.09 \\
HunyuanOCR-1.5 & 82.15\,/\,84.47 & 64.22\,/\,63.60 & 87.69\,/\,85.89 & 38.62\,/\,43.11 & 23.83\,/\,39.47 \\
PaddleOCR-VL-1.8 & 76.77\,/\,79.09 & 9.38\,/\,57.82 & 88.11\,/\,83.88 & 25.03\,/\,40.86 & 10.61\,/\,12.77 \\
MiniCPM-OCR 1.0 & \texttt{/} & \texttt{/} & \texttt{/} & \texttt{/} & \texttt{/} \\
OvisOCR3 & 86.20\,/\,86.12 & 57.12\,/\,62.16 & 54.79\,/\,30.93 & 26.84\,/\,54.52 & 2.35\,/\,17.09 \\
Xiaomi-OCR-0 & 10.40\,/\,10.59 & 0.18\,/\,1.01 & 3.17\,/\,3.43 & 0.09\,/\,0.07 & 0.00\,/\,0.00 \\
Qianfan-OCR & 26.43\,/\,21.92 & 2.55\,/\,5.44 & 9.28\,/\,2.08 & 0.61\,/\,0.73 & 0.07\,/\,0.02 \\
\bottomrule
\end{tabular*}
\end{table}

\begin{table}[htbp]
\centering\small
\setlength{\tabcolsep}{3pt}
\caption{CC-OCR track results. Micro F1 and Macro F1 average the subset scores within each track. NSES averages eligible images.}
\label{tab:vlm-cc-tracks}
\begin{tabular*}{\textwidth}{@{\extracolsep{\fill}}lcccccc@{}}
\toprule
Model & \multicolumn{3}{c}{Multi-scene} & \multicolumn{3}{c}{Multilingual} \\
\cmidrule(lr){2-4}\cmidrule(lr){5-7}
 & Micro F1 & Macro F1 & NSES & Micro F1 & Macro F1 & NSES \\
\midrule
OpenOCRv2 AR & 77.45 & 77.53 & 91.12 & 78.98 & 74.66 & 90.62 \\
OpenOCRv2 CTC & 76.43 & 76.30 & 90.30 & 77.16 & 73.62 & 89.71 \\
PP-OCRv6 Medium & 76.02 & 74.62 & 80.74 & 56.82 & 52.52 & 65.01 \\
\midrule
Qwen4-35B-A3B & 75.60 & 86.35 & 93.35 & 77.33 & 81.15 & 90.37 \\
HunyuanOCR-1.5 & 70.55 & 83.68 & 88.98 & 64.93 & 72.87 & 86.87 \\
PaddleOCR-VL-1.8 & 70.05 & 80.73 & 86.18 & 66.12 & 70.99 & 83.42 \\
MiniCPM-OCR 1.0 & 79.89 & 82.46 & 88.17 & 71.32 & 70.60 & 81.37 \\
OvisOCR3 & 63.58 & 79.57 & 87.13 & 61.23 & 75.64 & 85.93 \\
Xiaomi-OCR-0 & 81.92 & 82.46 & 89.85 & 72.12 & 63.68 & 77.97 \\
Qianfan-OCR & 56.84 & 83.37 & 90.20 & 45.07 & 75.88 & 87.03 \\
\bottomrule
\end{tabular*}
\end{table}

\begin{table}[htbp]
\centering\small
\setlength{\tabcolsep}{3pt}
\caption{CC-OCR document text subsets. Each cell gives Micro F1 and NSES, in that order.}
\label{tab:vlm-cc-doc}
\begin{tabular*}{\textwidth}{@{\extracolsep{\fill}}lccccc@{}}
\toprule
Model & CORD & FUNSD & IAM & zh\_doc & zh\_handwriting \\
\midrule
OpenOCRv2 AR & 88.79\,/\,99.20 & 83.03\,/\,98.65 & 79.19\,/\,94.20 & 91.56\,/\,96.94 & 85.33\,/\,92.69 \\
OpenOCRv2 CTC & 88.35\,/\,99.18 & 82.22\,/\,98.66 & 71.38\,/\,92.39 & 91.67\,/\,96.28 & 84.55\,/\,90.58 \\
PP-OCRv6 Medium & 90.65\,/\,98.40 & 84.68\,/\,98.67 & 71.03\,/\,90.62 & 90.86\,/\,94.32 & 87.08\,/\,88.68 \\
\midrule
Qwen4-35B-A3B & 93.92\,/\,99.37 & 87.88\,/\,98.56 & 96.57\,/\,98.42 & 92.99\,/\,96.38 & 66.39\,/\,92.46 \\
HunyuanOCR-1.5 & 91.71\,/\,98.42 & 85.01\,/\,95.83 & 94.62\,/\,97.27 & 62.86\,/\,93.84 & 47.65\,/\,91.34 \\
PaddleOCR-VL-1.8 & 90.91\,/\,98.24 & 87.74\,/\,98.82 & 93.25\,/\,96.69 & 86.53\,/\,95.00 & 87.16\,/\,90.94 \\
MiniCPM-OCR 1.0 & 90.12\,/\,98.86 & 86.59\,/\,97.90 & 94.18\,/\,97.36 & 76.13\,/\,93.75 & 84.48\,/\,86.00 \\
OvisOCR3 & 73.66\,/\,98.08 & 87.53\,/\,98.33 & 95.26\,/\,98.01 & 76.80\,/\,93.17 & 85.98\,/\,91.72 \\
Xiaomi-OCR-0 & 91.84\,/\,98.50 & 84.09\,/\,95.50 & 95.79\,/\,98.50 & 86.98\,/\,91.52 & 84.70\,/\,85.91 \\
Qianfan-OCR & 50.27\,/\,98.07 & 88.03\,/\,98.53 & 91.93\,/\,96.88 & 68.32\,/\,94.78 & 86.26\,/\,86.52 \\
\bottomrule
\end{tabular*}
\end{table}

\begin{table}[htbp]
\centering\small
\setlength{\tabcolsep}{3pt}
\caption{CC-OCR scene text subsets. Each cell gives Micro F1 and NSES, in that order.}
\label{tab:vlm-cc-scene}
\begin{tabular*}{\textwidth}{@{\extracolsep{\fill}}lccccc@{}}
\toprule
Model & Hieragent & IC15 & InverseText & TotalText & zh\_scene \\
\midrule
OpenOCRv2 AR & 81.25\,/\,95.74 & 52.59\,/\,94.65 & 50.78\,/\,82.54 & 59.03\,/\,90.72 & 79.77\,/\,84.94 \\
OpenOCRv2 CTC & 80.55\,/\,95.51 & 52.95\,/\,94.41 & 46.75\,/\,80.68 & 57.56\,/\,89.92 & 81.36\,/\,83.62 \\
PP-OCRv6 Medium & 81.36\,/\,92.62 & 54.90\,/\,90.62 & 28.01\,/\,50.41 & 55.47\,/\,72.07 & 82.32\,/\,80.90 \\
\midrule
Qwen4-35B-A3B & 85.28\,/\,92.97 & 36.51\,/\,93.42 & 61.77\,/\,95.48 & 77.27\,/\,95.61 & 9.99\,/\,81.94 \\
HunyuanOCR-1.5 & 30.54\,/\,88.81 & 66.95\,/\,83.03 & 37.19\,/\,91.07 & 79.62\,/\,94.56 & 82.76\,/\,77.44 \\
PaddleOCR-VL-1.8 & 69.45\,/\,90.04 & 16.14\,/\,87.16 & 15.30\,/\,77.20 & 30.34\,/\,90.67 & 79.86\,/\,72.75 \\
MiniCPM-OCR 1.0 & 64.71\,/\,86.35 & 64.02\,/\,91.30 & 76.86\,/\,91.06 & 76.56\,/\,92.09 & 76.02\,/\,67.52 \\
OvisOCR3 & 15.35\,/\,81.58 & 67.81\,/\,90.74 & 10.78\,/\,84.15 & 47.72\,/\,92.46 & 47.28\,/\,73.09 \\
Xiaomi-OCR-0 & 65.15\,/\,81.05 & 62.05\,/\,93.09 & 73.03\,/\,88.60 & 76.48\,/\,94.53 & 82.64\,/\,77.51 \\
Qianfan-OCR & 59.06\,/\,89.52 & 34.16\,/\,92.28 & 19.74\,/\,87.21 & 40.89\,/\,94.61 & 25.27\,/\,78.01 \\
\bottomrule
\end{tabular*}
\end{table}

\begin{table}[htbp]
\centering\small
\setlength{\tabcolsep}{3pt}
\caption{CC-OCR user-generated image subsets. Each cell gives Micro F1 and NSES, in that order.}
\label{tab:vlm-cc-ugc}
\begin{tabular*}{\textwidth}{@{\extracolsep{\fill}}lccc@{}}
\toprule
Model & ugc\_laion & zh\_dense & zh\_vertical \\
\midrule
OpenOCRv2 AR & 76.88\,/\,96.69 & 88.50\,/\,93.22 & 90.16\,/\,97.55 \\
OpenOCRv2 CTC & 76.68\,/\,96.63 & 89.30\,/\,92.93 & 90.30\,/\,97.19 \\
PP-OCRv6 Medium & 73.21\,/\,92.27 & 93.07\,/\,93.12 & 95.58\,/\,95.27 \\
\midrule
Qwen4-35B-A3B & 84.67\,/\,97.50 & 93.16\,/\,95.51 & 96.40\,/\,96.02 \\
HunyuanOCR-1.5 & 84.23\,/\,95.41 & 89.66\,/\,90.68 & 64.32\,/\,93.72 \\
PaddleOCR-VL-1.8 & 68.46\,/\,95.30 & 89.99\,/\,92.78 & 95.56\,/\,94.80 \\
MiniCPM-OCR 1.0 & 83.32\,/\,93.95 & 71.08\,/\,90.20 & 94.53\,/\,92.41 \\
OvisOCR3 & 78.59\,/\,93.07 & 52.72\,/\,85.60 & 87.13\,/\,83.64 \\
Xiaomi-OCR-0 & 82.09\,/\,95.88 & 87.28\,/\,89.69 & 92.89\,/\,90.81 \\
Qianfan-OCR & 48.84\,/\,96.09 & 48.73\,/\,91.54 & 77.48\,/\,94.80 \\
\bottomrule
\end{tabular*}
\end{table}

\begin{table}[htbp]
\centering\small
\setlength{\tabcolsep}{3pt}
\caption{CC-OCR first five language subsets. Each cell gives Micro F1 and NSES, in that order.}
\label{tab:vlm-cc-lang1}
\begin{tabular*}{\textwidth}{@{\extracolsep{\fill}}lccccc@{}}
\toprule
Model & Arabic & French & German & Italian & Japanese \\
\midrule
OpenOCRv2 AR & 86.38\,/\,88.15 & 73.20\,/\,94.47 & 75.16\,/\,92.03 & 81.50\,/\,92.79 & 85.05\,/\,84.59 \\
OpenOCRv2 CTC & 82.23\,/\,84.47 & 73.39\,/\,94.14 & 71.29\,/\,91.95 & 81.07\,/\,92.46 & 85.24\,/\,83.09 \\
PP-OCRv6 Medium & 31.05\,/\,19.05 & 84.93\,/\,88.39 & 54.32\,/\,87.47 & 86.18\,/\,88.43 & 86.91\,/\,76.37 \\
\midrule
Qwen4-35B-A3B & 78.89\,/\,90.61 & 92.04\,/\,94.95 & 85.92\,/\,91.69 & 75.18\,/\,93.36 & 73.75\,/\,81.36 \\
HunyuanOCR-1.5 & 31.17\,/\,81.22 & 85.33\,/\,94.04 & 81.68\,/\,90.08 & 65.41\,/\,90.81 & 51.75\,/\,75.66 \\
PaddleOCR-VL-1.8 & 80.31\,/\,81.05 & 87.12\,/\,93.52 & 49.52\,/\,88.47 & 64.96\,/\,90.03 & 72.83\,/\,73.02 \\
MiniCPM-OCR 1.0 & 63.93\,/\,76.53 & 87.87\,/\,91.41 & 83.24\,/\,86.37 & 85.68\,/\,87.96 & 58.29\,/\,67.12 \\
OvisOCR3 & 50.31\,/\,85.00 & 91.01\,/\,93.07 & 54.61\,/\,88.90 & 87.02\,/\,89.63 & 33.86\,/\,72.84 \\
Xiaomi-OCR-0 & 68.88\,/\,68.09 & 86.89\,/\,91.58 & 82.64\,/\,89.75 & 83.44\,/\,89.94 & 77.88\,/\,73.10 \\
Qianfan-OCR & 32.25\,/\,80.68 & 35.24\,/\,94.02 & 37.14\,/\,90.62 & 45.76\,/\,91.07 & 25.75\,/\,76.37 \\
\bottomrule
\end{tabular*}
\end{table}

\begin{table}[htbp]
\centering\small
\setlength{\tabcolsep}{3pt}
\caption{CC-OCR remaining five language subsets. Each cell gives Micro F1 and NSES, in that order.}
\label{tab:vlm-cc-language}
\begin{tabular*}{\textwidth}{@{\extracolsep{\fill}}lccccc@{}}
\toprule
Model & Korean & Portuguese & Russian & Spanish & Vietnamese \\
\midrule
OpenOCRv2 AR & 83.39\,/\,86.88 & 80.20\,/\,95.64 & 73.94\,/\,86.82 & 80.60\,/\,93.75 & 70.35\,/\,91.14 \\
OpenOCRv2 CTC & 85.43\,/\,85.26 & 78.22\,/\,95.24 & 68.60\,/\,86.78 & 79.59\,/\,93.38 & 66.55\,/\,90.38 \\
PP-OCRv6 Medium & 33.77\,/\,21.42 & 69.64\,/\,93.19 & 8.12\,/\,13.04 & 80.22\,/\,89.32 & 33.10\,/\,73.72 \\
\midrule
Qwen4-35B-A3B & 37.48\,/\,83.66 & 86.16\,/\,95.21 & 86.50\,/\,86.30 & 88.78\,/\,93.95 & 68.59\,/\,92.64 \\
HunyuanOCR-1.5 & 84.79\,/\,78.42 & 86.87\,/\,93.19 & 81.23\,/\,83.78 & 41.78\,/\,91.36 & 39.30\,/\,90.20 \\
PaddleOCR-VL-1.8 & 39.95\,/\,69.16 & 86.16\,/\,91.96 & 50.14\,/\,72.14 & 70.49\,/\,90.76 & 59.76\,/\,84.14 \\
MiniCPM-OCR 1.0 & 49.61\,/\,68.83 & 86.53\,/\,90.28 & 62.46\,/\,76.69 & 84.49\,/\,88.73 & 51.06\,/\,79.81 \\
OvisOCR3 & 29.71\,/\,74.49 & 64.66\,/\,92.85 & 83.67\,/\,83.30 & 62.52\,/\,91.28 & 54.90\,/\,87.97 \\
Xiaomi-OCR-0 & 53.75\,/\,52.13 & 84.21\,/\,91.25 & 73.59\,/\,60.79 & 83.14\,/\,91.95 & 26.76\,/\,71.18 \\
Qianfan-OCR & 28.58\,/\,78.37 & 83.62\,/\,93.10 & 24.38\,/\,84.02 & 85.82\,/\,92.41 & 52.17\,/\,89.75 \\
\bottomrule
\end{tabular*}
\end{table}

\begin{table}[htbp]
\centering\small
\setlength{\tabcolsep}{3pt}
\caption{Task scores on the OCRBench v2 Subset. Recognition and spotting cells give the official score followed by NSES. Grounding and counting cells give the official score. The crop task has 800 samples and each other task has 200. \texttt{/} denotes an unavailable score.}
\label{tab:vlm-ocrbench}
\resizebox{\textwidth}{!}{%
\begin{tabular}{lccccccc}
\toprule
Model & \shortstack{Crop\\rec.} & \shortstack{Region\\rec.} & \shortstack{Full-page\\EN} & \shortstack{Full-page\\CN} & Spotting & Grounding & Counting \\
\midrule
OpenOCRv2 AR & 78.12\,/\,94.02 & 65.54\,/\,91.64 & 79.11\,/\,98.18 & 66.52\,/\,87.43 & 64.23\,/\,59.55 & 52.96 & 87.17 \\
OpenOCRv2 CTC & 74.25\,/\,93.14 & 65.48\,/\,91.75 & 79.60\,/\,98.56 & 65.75\,/\,86.94 & 62.89\,/\,59.10 & 52.80 & 88.10 \\
PP-OCRv6 Medium & 72.75\,/\,92.59 & 63.33\,/\,86.57 & 81.50\,/\,98.41 & 70.55\,/\,86.89 & 45.40\,/\,51.80 & 38.97 & 80.14 \\
\midrule
Qwen4-35B-A3B & 75.61\,/\,92.68 & 68.46\,/\,95.56 & 84.80\,/\,99.25 & 78.52\,/\,95.20 & 73.34\,/\,58.74 & 65.45 & 40.60 \\
HunyuanOCR-1.5 & 77.38\,/\,92.69 & 68.53\,/\,95.69 & 82.92\,/\,98.83 & 77.56\,/\,88.23 & 64.77\,/\,49.90 & 53.90 & 90.39 \\
PaddleOCR-VL-1.8 & 72.71\,/\,90.43 & 67.01\,/\,93.05 & 81.75\,/\,98.96 & 72.66\,/\,90.05 & 66.69\,/\,55.52 & 54.90 & 81.36 \\
MiniCPM-OCR 1.0 & 75.75\,/\,92.90 & 68.30\,/\,95.73 & 83.42\,/\,98.09 & 78.31\,/\,87.81 & \texttt{/} & \texttt{/} & \texttt{/} \\
OvisOCR3 & 80.62\,/\,93.10 & 51.61\,/\,81.84 & 84.38\,/\,98.96 & 79.35\,/\,90.24 & 66.66\,/\,55.23 & 70.42 & 85.86 \\
Xiaomi-OCR-0 & 77.32\,/\,93.00 & 68.83\,/\,95.53 & 81.86\,/\,97.18 & 73.21\,/\,84.65 & 7.04\,/\,55.69 & 0.06 & 12.61 \\
Qianfan-OCR & 66.32\,/\,88.26 & 68.17\,/\,95.40 & 84.15\,/\,98.98 & 80.23\,/\,93.47 & 18.17\,/\,34.23 & 19.57 & 37.31 \\
\bottomrule
\end{tabular}
}
\end{table}

\FloatBarrier
\subsection{GPU Latency}
\label{app:vlm-speed}

Table~\ref{tab:vlm-speed} breaks down mean single-image latency by benchmark and gives the latency for supplied crops. The same fixed sample consists of 50 ICDAR Series images, 230 CC-OCR images, 60 OCRBench v2 images, and 100 English text crops. Each timed model uses a single NVIDIA RTX 3090 with four physical CPU cores assigned to the timing process. The dedicated OCR measurements use FP32 and an Intel Xeon Gold 6326. The VLM measurements use BF16 and an Intel Xeon Gold 6226R. Each inference mode has ten warm-up requests followed by three passes with one image per request, yielding 1,020 calls for detection and recognition and 300 for crop recognition. We synchronize CUDA at the timing boundaries. The measured interval includes preprocessing, device transfers, inference, and conversion of the output. Image decoding and question-directed cropping are completed before timing.

For the detection and recognition timing, each VLM is asked to return localized text on the image. We use its spotting prompt or the shared spotting template and allow up to 12,288 output tokens. Crop timing uses the model's transcription prompt and a 256-token budget. Both tasks include output decoding.

\begin{table}[htbp]
\centering\small
\setlength{\tabcolsep}{3pt}
\caption{Mean GPU latency in milliseconds per image or crop, measured on one RTX 3090. \texttt{/} denotes an unavailable measurement.}
\label{tab:vlm-speed}
\begin{tabular*}{\textwidth}{@{\extracolsep{\fill}}lccccc@{}}
\toprule
Model & \multicolumn{4}{c}{Detection + recognition} & Crop recognition \\
\cmidrule(lr){2-5}
 & ICDAR Series & CC-OCR & OCRBench v2 & Overall & English crops \\
\midrule
OpenOCRv2 AR & 475.12 & 429.19 & 525.12 & 452.88 & 22.87 \\
OpenOCRv2 CTC & 253.53 & 252.09 & 275.28 & 256.39 & 10.31 \\
PP-OCRv6 Medium & 1072.44 & 845.69 & 977.28 & 902.26 & 98.39 \\
\midrule
Qwen4-35B-A3B & \texttt{/} & \texttt{/} & \texttt{/} & \texttt{/} & \texttt{/} \\
HunyuanOCR-1.5 & 21902.25 & 12843.86 & 12117.17 & 14047.74 & 119.87 \\
PaddleOCR-VL-1.8 & 21343.79 & 12740.50 & 10831.28 & 13668.77 & 84.83 \\
MiniCPM-OCR 1.0 & 75945.83 & 21087.74 & 16040.50 & 28264.42 & 201.56 \\
OvisOCR3 & 99017.13 & 25013.78 & 28655.20 & 36539.23 & 165.26 \\
Xiaomi-OCR-0 & 85614.29 & 36779.02 & 37353.59 & 44062.07 & 153.79 \\
Qianfan-OCR & 29362.45 & 24939.25 & 30495.71 & 26570.27 & 497.42 \\
\bottomrule
\end{tabular*}
\end{table}

\section{Zero-Shot Comparison on Recognition, Detection, and Spotting Benchmarks}
\label{app:zero-shot-comparison}

To complement the general OCR benchmarks in the main paper, we evaluate OpenOCRv2 on standard benchmarks for text recognition, text detection, and end-to-end text spotting. Recognition measures transcription accuracy on text crops, detection measures text localization, and spotting evaluates localization and transcription jointly. We compare published results for methods developed for each task with our measurements of pretrained dedicated OCR systems. Our measurements use fixed pretrained weights without additional benchmark-specific fine-tuning, while published results retain their reported settings.

\subsection{Scene Text Recognition}

\label{app:zero-shot-recognition}

We evaluate standalone text recognition on TextMuSS-Bench~\citep{scriptmoe}, BCTR~\citep{bctr}, and Union14M-Benchmark~\citep{union14m}, covering ten scripts, four Chinese subsets, and seven English subsets. The three benchmarks contain 10,899, 133,284, and 407,888 crops, respectively. We evaluate the two OpenOCRv2 pipelines and the eight dedicated OCR systems on all 552,071 crops, with detection bypassed. Zero-shot evaluation uses pretrained recognizers without additional benchmark-specific fine-tuning in these experiments. Each system retains its native preprocessing and decoding, and language-specific recognizers are selected using the subset metadata. All scripts are evaluated with the available recognizer, and no samples are excluded because of language coverage. Tables~\ref{tab:str-textmuss} and~\ref{tab:str-bctr-union14m} report our measurements alongside the scene text recognition (STR) results provided in ScriptMoE~\citep{scriptmoe}. We evaluate the end-to-end version of OpenOCR-MLT released by ScriptMoE. Its accuracy may differ from that of the recognition-specific version reported in ScriptMoE. We use the same recognition scoring script. Accuracy measures exact transcription matches after Unicode NFKC normalization, whitespace and Unicode punctuation/symbol removal, and lowercasing. TextMuSS-Bench additionally reports $1-\mathrm{NED}$, where each edit distance is divided by the longer string length and averaged over samples before subtraction from one. Following the reference script, this edit similarity is computed before the accuracy-specific filtering and lowercasing. Each benchmark average gives equal weight to its subsets and the two TextMuSS-Bench metrics are averaged separately.

Among the evaluated dedicated OCR systems, OpenOCRv2 AR achieves the highest BCTR average of 87.06\%, including 99.59\% on Document and 90.86\% on Web. Its averages on TextMuSS-Bench and Union14M-Benchmark are 78.02\% and 87.99\%. OpenOCRv2 AR exceeds its CTC counterpart on all 21 subsets, with average gains of 5.89, 4.81, and 9.77 percentage points on TextMuSS-Bench, BCTR, and Union14M-Benchmark, respectively. The largest subset gain is on Multi-Oriented text, where AR reaches 85.68\% compared with 50.47\% for CTC. On Multi-Words, AR obtains 91.31\%, the highest accuracy among the methods listed in the table. The above results demonstrate the outstanding generalization ability of the OpenOCRv2 recognition model. The recognizer maintains leading performance on standard scene text recognition benchmarks after training on a large collection of data from diverse scenarios.

\begin{table*}[t]
\centering
\small
\caption{Recognition performance on TextMuSS-Bench. Each cell reports accuracy (\%) / $1-\mathrm{NED}$ and a leading decimal point denotes a value below one. Avg is the arithmetic mean over all ten scripts for each metric. Published STR results are taken from ScriptMoE~\citep{scriptmoe} and dedicated OCR systems are evaluated in this work. Best results are in \textbf{bold} and second-best results are \underline{underlined}, with ties at the displayed precision sharing the same formatting.}
\label{tab:str-textmuss}
\resizebox{\textwidth}{!}{%
\begin{tabular}{l|cccccccccc|c}
\toprule
Method & Arabic & Bangla & Chinese & Hindi & Japanese & Korean & Latin & Russian & Thai & Tibetan & Avg \\
\midrule
\multicolumn{12}{c}{\textit{Published STR Methods}}\\
CRNN~\cite{crnn} & {\scriptsize 42.77~/~.72} & {\scriptsize 55.47~/~.82} & {\scriptsize 64.00~/~.80} & {\scriptsize 63.87~/~.86} & {\scriptsize 44.28~/~.66} & {\scriptsize 70.10~/~.82} & {\scriptsize 82.38~/~.90} & {\scriptsize 30.93~/~.44} & {\scriptsize 53.13~/~.72} & {\scriptsize 48.60~/~.85} & {\scriptsize 55.55~/~.76} \\
ABINet~\cite{abinet} & {\scriptsize 61.06~/~.84} & {\scriptsize 69.47~/~.90} & {\scriptsize 82.15~/~.94} & {\scriptsize 79.90~/~.94} & {\scriptsize 58.08~/~.83} & {\scriptsize 81.74~/~.90} & {\scriptsize 88.84~/~\underline{.95}} & {\scriptsize 50.76~/~.46} & {\scriptsize 53.20~/~.82} & {\scriptsize 73.88~/~.92} & {\scriptsize 69.91~/~.85} \\
SVTR~\cite{svtr} & {\scriptsize 64.68~/~.83} & {\scriptsize 75.83~/~\underline{.92}} & {\scriptsize 83.38~/~.94} & {\scriptsize 81.42~/~.93} & {\scriptsize 60.44~/~.81} & {\scriptsize 83.95~/~.91} & {\scriptsize 90.06~/~\underline{.95}} & {\scriptsize 52.75~/~.46} & {\scriptsize 58.80~/~.82} & {\scriptsize 78.65~/~.93} & {\scriptsize 73.00~/~.85} \\
CPPD~\cite{cppd} & {\scriptsize 67.02~/~.81} & {\scriptsize 78.12~/~.87} & {\scriptsize 78.77~/~.85} & {\scriptsize 79.39~/~.87} & {\scriptsize 57.24~/~.73} & {\scriptsize 81.74~/~.88} & {\scriptsize 88.36~/~.92} & {\scriptsize 40.13~/~.67} & {\scriptsize 52.53~/~.72} & {\scriptsize 73.60~/~.85} & {\scriptsize 69.69~/~.82} \\
SVTRv2~\cite{svtrv2} & {\scriptsize 70.85~/~.86} & {\scriptsize 83.46~/~\underline{.92}} & {\scriptsize 93.23~/~\underline{.97}} & {\scriptsize 84.73~/~.94} & {\scriptsize 66.67~/~.85} & {\scriptsize 85.86~/~\underline{.92}} & {\scriptsize 91.52~/~\underline{.95}} & {\scriptsize 47.91~/~.41} & {\scriptsize 66.27~/~.83} & {\scriptsize 85.39~/~\underline{.95}} & {\scriptsize 77.59~/~.86} \\
MDiff4STR~\cite{mdiff} & {\scriptsize 72.13~/~.84} & {\scriptsize 83.46~/~.90} & {\scriptsize 88.31~/~.92} & {\scriptsize 83.21~/~.90} & {\scriptsize 66.50~/~.79} & {\scriptsize 85.13~/~.90} & {\scriptsize 91.03~/~.94} & {\scriptsize 42.31~/~.68} & {\scriptsize 57.33~/~.75} & {\scriptsize 75.84~/~.86} & {\scriptsize 74.53~/~.85} \\
NRTR~\cite{nrtr} & {\scriptsize 67.66~/~.84} & {\scriptsize 79.64~/~.89} & {\scriptsize 81.23~/~.91} & {\scriptsize 83.21~/~.92} & {\scriptsize 60.44~/~.80} & {\scriptsize 81.15~/~.89} & {\scriptsize 89.97~/~.94} & {\scriptsize 58.53~/~.45} & {\scriptsize 59.39~/~.82} & {\scriptsize 71.07~/~.91} & {\scriptsize 73.23~/~.84} \\
SEED~\cite{qiao2020seed} & {\scriptsize 66.60~/~.80} & {\scriptsize 80.92~/~.89} & {\scriptsize 84.62~/~.90} & {\scriptsize 83.46~/~.90} & {\scriptsize 62.12~/~.75} & {\scriptsize 82.77~/~.88} & {\scriptsize 90.64~/~.94} & {\scriptsize 51.80~/~.72} & {\scriptsize 56.53~/~.76} & {\scriptsize 76.40~/~.87} & {\scriptsize 73.59~/~.84} \\
PARSeq~\cite{parseq} & {\scriptsize 67.87~/~.87} & {\scriptsize 78.12~/~\underline{.92}} & {\scriptsize 87.08~/~\underline{.97}} & {\scriptsize 83.21~/~.95} & {\scriptsize 65.15~/~.85} & {\scriptsize 84.98~/~\underline{.92}} & {\scriptsize 90.81~/~\textbf{.96}} & {\scriptsize 61.01~/~.47} & {\scriptsize 62.67~/~.82} & {\scriptsize 84.55~/~\underline{.95}} & {\scriptsize 76.55~/~.87} \\
MAERec~\cite{union14m} & {\scriptsize \underline{76.17}~/~.85} & {\scriptsize 80.15~/~.87} & {\scriptsize 92.92~/~.95} & {\scriptsize 86.01~/~.90} & {\scriptsize 68.35~/~.78} & {\scriptsize 86.16~/~.90} & {\scriptsize 92.13~/~.94} & {\scriptsize 52.66~/~.71} & {\scriptsize 63.73~/~.77} & {\scriptsize \underline{86.80}~/~.91} & {\scriptsize 78.51~/~.86} \\
CDistNet~\cite{cdistnet} & {\scriptsize 71.28~/~.87} & {\scriptsize 82.95~/~\underline{.92}} & {\scriptsize 89.23~/~.96} & {\scriptsize 85.50~/~.95} & {\scriptsize 67.51~/~\underline{.86}} & {\scriptsize 85.42~/~.91} & {\scriptsize 91.18~/~\underline{.95}} & {\scriptsize 59.49~/~.45} & {\scriptsize 64.13~/~.83} & {\scriptsize 82.87~/~.94} & {\scriptsize 77.96~/~.86} \\
SMTR~\cite{smtr} & {\scriptsize 70.43~/~.83} & {\scriptsize 77.86~/~.91} & {\scriptsize 88.92~/~.96} & {\scriptsize 85.24~/~.94} & {\scriptsize 65.32~/~.84} & {\scriptsize 85.27~/~.91} & {\scriptsize 91.06~/~\underline{.95}} & {\scriptsize 51.99~/~.44} & {\scriptsize 62.93~/~.84} & {\scriptsize 82.87~/~.93} & {\scriptsize 76.19~/~.86} \\
SVTRv2-AR~\cite{unionst} & {\scriptsize 75.11~/~\underline{.91}} & {\scriptsize \underline{87.79}~/~\textbf{.94}} & {\scriptsize 94.15~/~\underline{.97}} & {\scriptsize \textbf{87.28}~/~\underline{.96}} & {\scriptsize 69.36~/~\textbf{.87}} & {\scriptsize 85.86~/~\textbf{.93}} & {\scriptsize \underline{92.27}~/~\underline{.95}} & {\scriptsize 59.30~/~.45} & {\scriptsize \underline{69.60}~/~\underline{.85}} & {\scriptsize \underline{86.80}~/~\underline{.95}} & {\scriptsize 80.75~/~.88} \\
ScriptMoE~\cite{scriptmoe} & {\scriptsize \textbf{78.09}~/~\textbf{.92}} & {\scriptsize \textbf{88.30}~/~\textbf{.94}} & {\scriptsize \textbf{95.38}~/~\textbf{.98}} & {\scriptsize 86.77~/~\textbf{.97}} & {\scriptsize \textbf{71.21}~/~\textbf{.87}} & {\scriptsize \textbf{87.19}~/~\textbf{.93}} & {\scriptsize 91.67~/~\textbf{.96}} & {\scriptsize 61.20~/~.72} & {\scriptsize \textbf{72.00}~/~\textbf{.86}} & {\scriptsize \textbf{88.76}~/~\textbf{.96}} & {\scriptsize \textbf{82.06}~/~\textbf{.91}} \\
\midrule
\multicolumn{12}{c}{\textit{Dedicated OCR Systems (zero-shot)}}\\
PP-OCRv6 Medium & {\scriptsize 0.00~/~.00} & {\scriptsize 0.00~/~.02} & {\scriptsize 82.77~/~.88} & {\scriptsize 0.25~/~.02} & {\scriptsize 57.74~/~.75} & {\scriptsize 1.03~/~.05} & {\scriptsize 87.71~/~.93} & {\scriptsize 0.00~/~.06} & {\scriptsize 0.00~/~.04} & {\scriptsize 0.00~/~.00} & {\scriptsize 22.95~/~.28} \\
OpenOCR-MLT & {\scriptsize \textbf{78.09}~/~.90} & {\scriptsize \textbf{88.30}~/~\textbf{.94}} & {\scriptsize \underline{95.08}~/~\textbf{.98}} & {\scriptsize \underline{87.02}~/~\underline{.96}} & {\scriptsize \underline{70.37}~/~\underline{.86}} & {\scriptsize \underline{87.04}~/~\underline{.92}} & {\scriptsize \textbf{92.74}~/~\textbf{.96}} & {\scriptsize \textbf{68.60}~/~.73} & {\scriptsize 66.53~/~.84} & {\scriptsize 83.71~/~\underline{.95}} & {\scriptsize \underline{81.75}~/~\underline{.90}} \\
OpenOCR & {\scriptsize 0.00~/~.00} & {\scriptsize 0.00~/~.02} & {\scriptsize 81.23~/~.87} & {\scriptsize 0.25~/~.02} & {\scriptsize 21.72~/~.42} & {\scriptsize 1.03~/~.03} & {\scriptsize 84.16~/~.91} & {\scriptsize 0.00~/~.08} & {\scriptsize 0.00~/~.04} & {\scriptsize 0.00~/~.00} & {\scriptsize 18.84~/~.24} \\
Surya & {\scriptsize 48.30~/~.67} & {\scriptsize 21.12~/~.28} & {\scriptsize 68.31~/~.78} & {\scriptsize 61.07~/~.79} & {\scriptsize 46.97~/~.66} & {\scriptsize 57.00~/~.65} & {\scriptsize 78.91~/~.86} & {\scriptsize 45.64~/~.55} & {\scriptsize 20.27~/~.40} & {\scriptsize 0.00~/~.00} & {\scriptsize 44.76~/~.57} \\
docTR & {\scriptsize 0.00~/~.00} & {\scriptsize 0.00~/~.01} & {\scriptsize 0.00~/~.03} & {\scriptsize 0.25~/~.02} & {\scriptsize 0.34~/~.04} & {\scriptsize 0.29~/~.04} & {\scriptsize 79.13~/~.87} & {\scriptsize 0.00~/~.05} & {\scriptsize 0.00~/~.03} & {\scriptsize 0.00~/~.00} & {\scriptsize 8.00~/~.11} \\
EasyOCR & {\scriptsize 33.62~/~.69} & {\scriptsize 44.78~/~.68} & {\scriptsize 41.54~/~.57} & {\scriptsize 63.10~/~.82} & {\scriptsize 29.46~/~.51} & {\scriptsize 54.49~/~.68} & {\scriptsize 65.81~/~.74} & {\scriptsize 44.97~/~.67} & {\scriptsize 31.60~/~.69} & {\scriptsize 0.28~/~.00} & {\scriptsize 40.97~/~.61} \\
CnOCR & {\scriptsize 0.00~/~.00} & {\scriptsize 0.00~/~.02} & {\scriptsize 61.85~/~.76} & {\scriptsize 0.25~/~.02} & {\scriptsize 16.84~/~.38} & {\scriptsize 1.03~/~.04} & {\scriptsize 68.21~/~.81} & {\scriptsize 0.00~/~.08} & {\scriptsize 0.00~/~.04} & {\scriptsize 0.00~/~.00} & {\scriptsize 14.82~/~.21} \\
Tesseract & {\scriptsize 37.87~/~.66} & {\scriptsize 27.74~/~.39} & {\scriptsize 29.23~/~.28} & {\scriptsize 31.81~/~.59} & {\scriptsize 23.06~/~.32} & {\scriptsize 55.38~/~.67} & {\scriptsize 67.58~/~.77} & {\scriptsize 53.23~/~.71} & {\scriptsize 10.27~/~.53} & {\scriptsize 29.78~/~.68} & {\scriptsize 36.59~/~.56} \\
OpenOCRv2 CTC & {\scriptsize 58.30~/~.78} & {\scriptsize 71.76~/~.86} & {\scriptsize 89.54~/~.93} & {\scriptsize 76.08~/~.91} & {\scriptsize 60.94~/~.79} & {\scriptsize 81.00~/~.88} & {\scriptsize 89.65~/~.94} & {\scriptsize 66.03~/~\underline{.75}} & {\scriptsize 54.40~/~.80} & {\scriptsize 73.60~/~.92} & {\scriptsize 72.13~/~.86} \\
OpenOCRv2 AR & {\scriptsize 68.09~/~.82} & {\scriptsize 80.41~/~.87} & {\scriptsize 92.62~/~.96} & {\scriptsize 81.93~/~.93} & {\scriptsize 67.51~/~.85} & {\scriptsize 83.21~/~.89} & {\scriptsize 92.05~/~\textbf{.96}} & {\scriptsize \underline{67.27}~/~\textbf{.76}} & {\scriptsize 65.07~/~.81} & {\scriptsize 82.02~/~.94} & {\scriptsize 78.02~/~.88} \\
\bottomrule
\end{tabular}}
\end{table*}

\begin{table*}[t]
\centering
\small
\caption{Recognition accuracy (\%) on BCTR~\citep{bctr} (Chinese) and Union14M-Benchmark~\citep{union14m} (English). Avg is the arithmetic mean over the four and seven subsets, respectively. Published STR results are taken from ScriptMoE~\citep{scriptmoe} and dedicated OCR systems are evaluated in this work. Best results are in \textbf{bold} and second-best results are \underline{underlined}, with ties at the displayed precision sharing the same formatting.}
\label{tab:str-bctr-union14m}
\resizebox{\textwidth}{!}{%
\begin{tabular}{l|cccc|c||ccccccc|c}
\toprule
 & \multicolumn{5}{c||}{BCTR} & \multicolumn{8}{c}{Union14M-Benchmark} \\
Method & Document & Handwriting & Scene & Web & Avg & Curve & Multi-Oriented & Artistic & Contextless & Salient & Multi-Words & General & Avg \\
\midrule
\multicolumn{14}{c}{\textit{Published STR Methods}}\\
SVTRv2~\cite{svtrv2} & \underline{99.49} & 70.13 & 78.48 & 87.28 & 83.85 & 91.22 & 94.67 & 78.11 & 85.37 & 85.99 & 88.30 & 82.05 & 86.53 \\
ABINet~\cite{abinet} & 96.92 & 51.56 & 67.31 & 80.24 & 74.01 & 76.75 & 74.51 & 66.22 & 73.43 & 72.43 & 62.00 & 74.84 & 71.45 \\
PARSeq~\cite{parseq} & 98.58 & 65.70 & 78.08 & 86.77 & 82.28 & 81.53 & 89.55 & 71.44 & 82.03 & 80.38 & 84.20 & 81.40 & 81.51 \\
MAERec~\cite{union14m} & 98.98 & 70.78 & 81.72 & 88.71 & 85.05 & 90.48 & 93.64 & 80.22 & 87.42 & 88.71 & 89.51 & \underline{84.43} & 87.77 \\
CDistNet~\cite{cdistnet} & 97.94 & 65.87 & 76.44 & 85.97 & 81.56 & 88.09 & 90.80 & 74.44 & 84.08 & 84.61 & 87.09 & 81.54 & 84.38 \\
SMTR~\cite{smtr} & 99.14 & 66.62 & 78.07 & 87.48 & 82.83 & 89.82 & 94.59 & 77.67 & 84.72 & 85.36 & 87.82 & 82.41 & 86.06 \\
SVTRv2-AR~\cite{unionst} & 99.35 & 73.12 & 81.99 & 89.25 & 85.93 & 93.12 & 96.49 & 80.22 & 88.06 & 88.68 & \underline{90.35} & 83.78 & 88.67 \\
ScriptMoE~\cite{scriptmoe} & 99.47 & 74.79 & \textbf{83.35} & \underline{89.80} & \underline{86.85} & 93.49 & \underline{96.71} & 81.78 & 87.55 & 89.10 & 89.87 & 84.15 & \underline{88.95} \\
\midrule
\multicolumn{14}{c}{\textit{Dedicated OCR Systems (zero-shot)}}\\
PP-OCRv6 Medium & 99.33 & \textbf{81.29} & 67.08 & 82.77 & 82.61 & 62.12 & 18.19 & 71.44 & 83.06 & 62.65 & 82.87 & 70.90 & 64.46 \\
OpenOCR-MLT & 99.42 & 74.98 & 81.61 & 88.72 & 86.18 & \textbf{93.98} & \textbf{97.08} & \textbf{83.89} & \textbf{88.58} & \textbf{89.72} & 89.75 & \textbf{84.64} & \textbf{89.66} \\
OpenOCR & 96.08 & 63.97 & 70.85 & 83.88 & 78.70 & 40.27 & 9.35 & 61.00 & 80.49 & 47.57 & 79.13 & 63.39 & 54.46 \\
Surya & 95.78 & 34.03 & 34.81 & 63.10 & 56.93 & 13.11 & 37.91 & 31.33 & 54.04 & 22.52 & 70.21 & 56.10 & 40.75 \\
docTR & 2.55 & 2.54 & 0.00 & 0.00 & 1.27 & 3.26 & 1.61 & 20.33 & 47.11 & 9.02 & 48.61 & 50.40 & 25.76 \\
EasyOCR & 60.22 & 9.96 & 14.44 & 36.15 & 30.19 & 1.48 & 0.22 & 11.89 & 32.86 & 5.30 & 43.79 & 20.46 & 16.57 \\
CnOCR & 91.73 & 9.59 & 45.06 & 61.77 & 52.04 & 0.37 & 0.29 & 7.78 & 36.46 & 1.20 & 43.67 & 37.69 & 18.21 \\
Tesseract & 52.52 & 1.31 & 6.72 & 10.99 & 17.88 & 0.12 & 0.22 & 7.89 & 26.96 & 2.59 & 39.08 & 27.75 & 14.94 \\
OpenOCRv2 CTC & 99.40 & 67.28 & 74.28 & 88.04 & 82.25 & 85.70 & 50.47 & 76.56 & 86.52 & 82.33 & 89.14 & 76.77 & 78.21 \\
OpenOCRv2 AR & \textbf{99.59} & \underline{75.76} & \underline{82.03} & \textbf{90.86} & \textbf{87.06} & \underline{93.94} & 85.68 & \underline{83.11} & \underline{88.45} & \underline{89.27} & \textbf{91.31} & 84.15 & 87.99 \\
\bottomrule
\end{tabular}}
\end{table*}

\subsection{Scene Text Detection}
\label{app:zero-shot-detection}

We evaluate scene text detection (STD) on MSRA-TD500 (200 images), CTW1500 (500 images), ICDAR 2015 (500 images), and Total-Text (300 images). Table~\ref{tab:zero-shot-detection} reports recall, precision, and F-measure at IoU@0.5 using the evaluation code released with LRANet++~\citep{lranetpp}. The pretrained detectors remain fixed and retain their native preprocessing. The AR and CTC pipelines share one detector, reported once as OpenOCRv2-Det. Before scoring, we apply the same fixed postprocessing to all dedicated OCR systems to match the word-level annotations of ICDAR 2015 and Total-Text. Predicted regions are rectified and split at visual gaps between foreground components. The resulting word polygons are mapped back to the original image and inherit the parent detection confidence. This step uses only image content and predicted polygons. MSRA-TD500 and CTW1500 have text-line annotations and are evaluated without this splitting step. Recall and precision are taken at the confidence threshold that maximizes F-measure over the original evaluation grid. OpenOCRv2-Det ranks first or second among the eight detectors evaluated in the dedicated OCR comparison on all four datasets. It achieves an F-measure of 80.84\% on CTW1500, exceeding the strongest baseline, PP-OCRv6 Medium, by 12.44 percentage points. Its F-measures on MSRA-TD500, ICDAR 2015, and Total-Text are 85.11\%, 57.40\%, and 51.65\%, respectively, using the same pretrained detector across the four datasets.

\begin{table*}[t]
\centering
\small
\caption{Scene text detection results (\%). R, P, and F denote recall, precision, and F-measure at IoU@0.5. Published results and the external-data flag (Ext.) are taken from Table XII of LRANet++~\citep{lranetpp}. The symbols \(\checkmark\) and \(\times\) indicate the use and absence of external training data. \textsuperscript{*} denotes training with recognition supervision. Dedicated OCR results use the same fixed word segmentation on ICDAR 2015 and Total-Text before benchmark scoring. MSRA-TD500 and CTW1500 are evaluated without word segmentation. R and P are reported at the threshold maximizing F on the original evaluation grid. Best and second-best values among all listed methods are in \textbf{bold} and \underline{underlined}. \texttt{/} denotes an unreported value.}
\label{tab:zero-shot-detection}
\setlength{\tabcolsep}{4pt}
\begin{tabular}{l|c|ccc|ccc||ccc|ccc}
\toprule
\multirow{2}{*}{Method} & \multirow{2}{*}{Ext.} & \multicolumn{3}{c|}{MSRA-TD500} & \multicolumn{3}{c||}{CTW1500} & \multicolumn{3}{c|}{ICDAR 2015} & \multicolumn{3}{c}{Total-Text} \\
 & & R & P & F & R & P & F & R & P & F & R & P & F \\
\midrule
\multicolumn{14}{c}{\textit{Published STD Methods}}\\
DRRG~\citep{drrg} & \(\checkmark\) & 82.30 & 88.10 & 85.10 & 83.00 & 86.00 & 84.50 & 84.70 & 88.50 & 86.60 & 84.90 & 86.60 & 85.80 \\
TextBPN~\citep{textbpn} & \(\checkmark\) & 84.50 & 86.60 & 85.60 & 83.60 & 86.50 & 85.00 & / & / & / & 85.20 & 90.80 & 87.90 \\
FSG~\citep{fsg} & \(\checkmark\) & 84.80 & 91.60 & 88.10 & 82.40 & 88.10 & 85.20 & 87.30 & 90.90 & 89.10 & 85.70 & 90.70 & 88.10 \\
TextPMs~\citep{textpms} & \(\checkmark\) & 87.00 & 91.00 & 88.90 & 83.80 & 87.80 & 85.70 & 84.90 & 89.90 & 87.40 & 87.70 & 90.00 & 88.80 \\
DB++~\citep{dbpp} & \(\checkmark\) & 83.30 & 91.50 & 87.20 & 82.80 & 87.90 & 85.30 & 83.90 & 90.90 & 87.30 & 83.20 & 88.90 & 86.00 \\
TextBPN++~\citep{textbpnpp} & \(\checkmark\) & 86.80 & \underline{93.70} & \underline{90.10} & 84.70 & 88.30 & 86.50 & / & / & / & 87.90 & 92.40 & \underline{90.10} \\
CBNet~\citep{cbnet} & \(\checkmark\) & 84.80 & 91.10 & 87.80 & 81.90 & 89.00 & 85.30 & / & / & / & 82.50 & 90.10 & 86.10 \\
STD~\citep{spotlightdet} & \(\checkmark\) & 86.90 & 92.80 & 89.80 & 84.90 & 88.50 & 86.70 & 85.20 & 88.90 & 87.00 & 83.90 & 90.70 & 87.20 \\
IAST~\citep{iast}\textsuperscript{*} & \(\times\) & / & / & / & 84.80 & 89.20 & 86.90 & 86.60 & 92.50 & 89.50 & 85.20 & \textbf{94.70} & 89.70 \\
TextRay~\citep{textray} & \(\checkmark\) & / & / & / & 80.40 & 82.80 & 81.60 & / & / & / & 77.90 & 83.50 & 80.60 \\
FCENet~\citep{fcenet} & \(\times\) & / & / & / & 80.70 & 85.70 & 83.10 & 84.20 & 85.10 & 84.60 & 79.80 & 87.40 & 83.40 \\
ABCNet v2~\citep{abcnetv2}\textsuperscript{*} & \(\checkmark\) & 81.30 & 89.40 & 85.20 & 83.80 & 85.60 & 84.70 & 86.00 & 90.40 & 88.10 & 84.10 & 89.20 & 87.00 \\
TextDCT~\citep{textdct} & \(\times\) & / & / & / & 81.50 & 84.70 & 83.10 & 83.70 & 86.90 & 85.30 & 80.50 & 85.80 & 83.00 \\
TPSNet~\citep{tpsnet}\textsuperscript{*} & \(\checkmark\) & / & / & / & 86.30 & 88.70 & 87.50 & 87.80 & 90.50 & 89.10 & 86.80 & 90.20 & 88.50 \\
CT-Net~\citep{ctnet} & \(\times\) & 80.40 & 89.80 & 84.80 & 82.70 & 87.90 & 85.20 & 85.60 & 88.10 & 86.80 & 83.60 & 89.20 & 86.30 \\
DPText-DETR~\citep{dptextdetr} & \(\checkmark\) & / & / & / & 86.20 & 91.70 & 88.80 & / & / & / & 86.40 & 91.80 & 89.00 \\
DeepSolo~\citep{deepsolo}\textsuperscript{*} & \(\checkmark\) & / & / & / & 85.00 & \textbf{93.20} & \underline{88.90} & 87.40 & \underline{92.80} & 90.00 & 82.10 & \underline{93.10} & 87.30 \\
OmniParser~\citep{omniparser}\textsuperscript{*} & \(\checkmark\) & / & / & / & \underline{87.60} & 87.90 & 87.80 & \textbf{91.00} & 90.30 & \underline{90.70} & \underline{88.60} & 88.40 & 88.50 \\
LayoutFormer~\citep{layoutformer} & \(\checkmark\) & \underline{88.30} & 92.00 & \underline{90.10} & 84.30 & 88.20 & 86.20 & / & / & / & 85.00 & 89.30 & 87.10 \\
LRANet~\citep{lranet} & \(\times\) & 85.30 & 89.10 & 87.20 & 84.90 & 89.10 & 86.90 & / & / & / & 85.70 & 90.50 & 88.10 \\
LRANet++~\citep{lranetpp} & \(\times\) & 86.30 & 88.50 & 87.40 & 85.30 & 89.10 & 87.20 & 86.70 & 89.60 & 88.10 & 85.20 & 91.10 & 88.10 \\
LRANet++~\citep{lranetpp} & \(\checkmark\) & 87.00 & 92.80 & 89.80 & 87.30 & 90.10 & \underline{88.90} & 87.30 & 91.80 & 89.50 & 87.50 & 91.80 & 89.60 \\
LRANet++~\citep{lranetpp}\textsuperscript{*} & \(\checkmark\) & \textbf{88.90} & \textbf{94.20} & \textbf{91.50} & \textbf{88.10} & \underline{92.80} & \textbf{90.30} & \underline{88.00} & \textbf{93.90} & \textbf{90.90} & \textbf{89.10} & 92.60 & \textbf{90.80} \\
\midrule
\multicolumn{14}{c}{\textit{Dedicated OCR Systems (zero-shot)}}\\
PP-OCRv6 Medium & / & 86.43 & 86.28 & 86.35 & 65.40 & 71.70 & 68.40 & 53.06 & 57.73 & 55.29 & 43.59 & 47.75 & 45.57 \\
OpenOCR & / & 83.85 & 69.22 & 75.84 & 58.67 & 41.71 & 48.76 & 54.12 & 44.67 & 48.94 & 54.43 & 41.90 & 47.35 \\
Surya & / & 32.82 & 55.04 & 41.12 & 42.19 & 62.62 & 50.41 & 18.05 & 23.57 & 20.45 & 28.36 & 42.72 & 34.09 \\
docTR & / & 6.70 & 17.41 & 9.68 & 22.47 & 26.68 & 24.39 & 46.94 & 40.22 & 43.32 & 28.77 & 74.50 & 41.51 \\
EasyOCR & / & 69.42 & 46.44 & 55.65 & 57.59 & 47.78 & 52.23 & 61.34 & 59.81 & 60.57 & 62.78 & 55.07 & 58.67 \\
CnOCR & / & 77.32 & 86.21 & 81.52 & 66.48 & 68.52 & 67.48 & 39.53 & 50.40 & 44.31 & 50.45 & 51.17 & 50.81 \\
Tesseract & / & 20.96 & 2.78 & 4.92 & 26.19 & 19.49 & 22.35 & 15.41 & 2.28 & 3.98 & 22.81 & 3.95 & 6.74 \\
OpenOCRv2-Det & / & 83.51 & 86.79 & 85.11 & 80.13 & 81.56 & 80.84 & 59.17 & 55.74 & 57.40 & 50.90 & 52.42 & 51.65 \\
\bottomrule
\end{tabular}
\end{table*}

\subsection{Scene Text Spotting}
\label{app:zero-shot-spotting}

We evaluate scene text spotting (STS) on CTW1500, Total-Text, Inverse-Text, and VinText, comprising 500, 300, 500, and 500 images, respectively. Each system pairs its detector with the corresponding pretrained recognizer through the same perspective crop extraction. Before scoring Total-Text, Inverse-Text, and VinText, we align predictions from the dedicated OCR systems with the word-level annotations using the same fixed postprocessing rules and parameters. Image gaps provide candidate word boundaries, and whitespace in the existing predicted transcription guides the assignment of words to the resulting regions. All non-whitespace characters and their order are preserved, and each word region inherits its parent detection confidence. CTW1500 is evaluated without word segmentation. We use the released LRANet++ evaluators for the three English datasets and the original VinText evaluator, following their transcription matching and ignore rules. All measured systems use no lexicon correction. Table~\ref{tab:zero-shot-spotting} compares their F-measures after postprocessing with the published results collected in LRANet++~\citep{lranetpp}. Published training-data variants retain separate rows, and all dedicated OCR systems use fixed pretrained checkpoints without additional benchmark-specific fine-tuning.
OpenOCRv2 AR and OpenOCRv2 CTC rank first and second, respectively, among the nine evaluated dedicated OCR systems on all four datasets. The AR pipeline achieves F-measures of 66.23\%, 48.34\%, 36.87\%, and 53.78\%, improving over the strongest of the seven baseline systems by 14.74, 9.12, 16.19, and 11.46 percentage points, respectively. On CTW1500, both pipelines also exceed the reported results of DeepSolo (64.20\%) and ESTextSpotter (64.90\%), with F-measures of 66.23\% for AR and 65.85\% for CTC.

\begin{table*}[t]
\centering
\small
\caption{Scene text spotting F-measure (\%). Published scores are taken from LRANet++~\citep{lranetpp}, using the None lexicon columns for the English datasets and the reported VinText results. Dictionary-guided (+D) variants are excluded. Target FT records separate benchmark fine-tuning for CTW1500, Total-Text, and VinText, including partial model fine-tuning. \(\checkmark\) indicates confirmed fine-tuning and \(\times\) indicates no additional fine-tuning in the evaluation setup. For published methods, FT is checked against the original papers or released training configurations. Dedicated OCR results use the same fixed word segmentation based on image content and predicted transcriptions on Total-Text, Inverse-Text, and VinText. CTW1500 is evaluated without word segmentation. All measured systems use frozen pretrained weights without lexicon correction. Best and second-best scores are in \textbf{bold} and \underline{underlined}. \texttt{/} denotes an unavailable result or detail.}
\label{tab:zero-shot-spotting}
\setlength{\tabcolsep}{6pt}
\begin{tabular}{l|ccc|cccc}
\toprule
\multirow{2}{*}{Method} & \multicolumn{3}{c|}{Target FT} & \multicolumn{4}{c}{F-measure (\%)} \\
\cmidrule(lr){2-4}\cmidrule(lr){5-8}
 & CTW1500 & Total-Text & VinText & CTW1500 & Total-Text & Inverse-Text & VinText \\
\midrule
\multicolumn{8}{c}{\textit{Published STS Methods}}\\
TextDragon~\citep{textdragon} & \(\checkmark\) & \(\checkmark\) & / & 39.70 & 48.80 & / & / \\
MANGO~\citep{mango} & \(\checkmark\) & / & / & 58.90 & 72.90 & / & / \\
ABCNet v2~\citep{abcnetv2} & / & / & / & 57.50 & 70.40 & 34.50 & / \\
TESTR~\citep{testr} & / & / & / & 56.00 & 73.30 & 61.90 & / \\
SwinTextSpotter~\citep{swintextspotter} & \(\checkmark\) & \(\checkmark\) & \(\checkmark\) & 51.80 & 74.30 & 55.40 & 71.10 \\
TPSNet~\citep{tpsnet} & / & / & / & 59.70 & 76.10 & / & / \\
SPTS~\citep{spts} & / & / & / & 63.60 & 74.20 & 38.30 & / \\
ABINet++~\citep{abinetpp} & \(\checkmark\) & \(\checkmark\) & / & 60.20 & 77.60 & / & / \\
DeepSolo~\citep{deepsolo} & \(\checkmark\) & \(\checkmark\) & / & 64.20 & 79.70 & 64.60 & / \\
UNITS~\citep{units} & \(\checkmark\) & \(\checkmark\) & / & 66.40 & 78.70 & / & / \\
SPTS v2~\citep{sptsv2} & \(\checkmark\) & \(\checkmark\) & / & 63.60 & 75.50 & 63.40 & / \\
ESTextSpotter~\citep{estextspotter} & / & \(\checkmark\) & \(\checkmark\) & 64.90 & 80.80 & / & \underline{73.60} \\
IAST~\citep{iast} & / & / & / & 62.40 & 71.90 & 68.80 & / \\
FastTextSpotter~\citep{fasttextspotter} & / & / & \(\checkmark\) & 56.00 & / & / & 73.00 \\
OmniParser~\citep{omniparser} & / & / & / & 66.80 & \underline{84.00} & / & / \\
LSGSpotter~\citep{lsgspotter} & \(\checkmark\) & \(\checkmark\) & / & \underline{68.90} & 81.50 & \underline{73.70} & / \\
LRANet++~\citep{lranetpp} & \(\checkmark\) & \(\checkmark\) & / & \textbf{70.70} & \textbf{84.60} & \textbf{75.30} & / \\
TTS~\citep{tts} & / & / & / & / & 78.20 & / & / \\
DeepSolo~\citep{deepsolo} & / & \(\checkmark\) & / & / & 82.50 & 68.80 & / \\
SwinTextSpotter v2~\citep{swintextspotterv2} & / & / & \(\checkmark\) & / & 78.60 & 64.80 & 73.10 \\
InstructOCR~\citep{instructocr} & / & / & / & / & 77.10 & / & / \\
ABCNet~\citep{abcnet} & / & / & \(\checkmark\) & / & / & / & 54.20 \\
Mask TextSpotter v3~\citep{masktextspotterv3} & / & / & \(\checkmark\) & / & / & / & 53.40 \\
LRANet++~\citep{lranetpp} & / & / & \(\checkmark\) & / & / & / & \textbf{75.60} \\
\midrule
\multicolumn{8}{c}{\textit{Dedicated OCR Systems (zero-shot)}}\\
PP-OCRv6 Medium & \(\times\) & \(\times\) & \(\times\) & 51.49 & 37.40 & 20.68 & 42.32 \\
OpenOCR & \(\times\) & \(\times\) & \(\times\) & 31.57 & 39.22 & 20.67 & 23.12 \\
Surya & \(\times\) & \(\times\) & \(\times\) & 26.11 & 22.86 & 9.03 & 33.14 \\
docTR & \(\times\) & \(\times\) & \(\times\) & 15.32 & 37.04 & 13.32 & 33.98 \\
EasyOCR & \(\times\) & \(\times\) & \(\times\) & 23.03 & 39.07 & 18.15 & 41.22 \\
CnOCR & \(\times\) & \(\times\) & \(\times\) & 31.63 & 33.43 & 13.05 & 17.72 \\
Tesseract & \(\times\) & \(\times\) & \(\times\) & 6.31 & 2.99 & 0.81 & 2.73 \\
OpenOCRv2 CTC & \(\times\) & \(\times\) & \(\times\) & 65.85 & 47.87 & 35.67 & 52.87 \\
OpenOCRv2 AR & \(\times\) & \(\times\) & \(\times\) & 66.23 & 48.34 & 36.87 & 53.78 \\
\bottomrule
\end{tabular}
\end{table*}

\section{Limitations}
\label{app:limitations}

Reading order and duplicate detections remain sources of error in full-page OCR. On English full-page OCR, the AR pipeline obtains an NSES of 98.18 and an official task score of 79.11 (Table~\ref{tab:ocrbench-text}). Inspection of the saved predictions shows that lines from adjacent columns can be interleaved and that overlapping regions can introduce repeated text. These errors affect the page transcription even when individual text regions are recognized correctly. Better reading-order estimation and duplicate-region suppression could improve full-page OCR.

Word boxes in the current pipeline are estimated from line-level predictions. For tasks requiring word boxes, we split recognized lines at whitespace and interpolate word coordinates within each line region according to character spans (Appendix~\ref{app:protocol}). This assumes approximately uniform character spacing and can give imprecise boundaries when character widths or spacing vary. Character-level alignment or direct word localization could improve the coordinates used for text spotting and grounding.

\end{document}